\documentclass{bytedance_seed}
\usepackage{graphicx}
\usepackage{booktabs}
\AddToHook{env/tabular/begin}{\setlength{\tabcolsep}{4pt}}
\usepackage{multirow}
\usepackage{wrapfig}
\usepackage{makecell}
\usepackage{xcolor}
\usepackage{forloop}
\usepackage{bm}
\usepackage{afterpage}
\usepackage{enumitem}
\usepackage[utf8]{inputenc} %
\usepackage[T1]{fontenc}    %
\usepackage{microtype}      %
\usepackage{capt-of}
\usepackage{xspace}
\usepackage{colortbl}
\usepackage{amsmath,amssymb,amsfonts,dsfont,pifont,bm,bbm,mathrsfs,mathtools,nicefrac,bbding}
\usepackage{algorithm,algpseudocode,listings,forloop}
\usepackage{adjustbox,diagbox,threeparttable,hhline}
\definecolor{citeblue}{RGB}{48,111,186}
\usepackage{hyperref}
\usepackage{cleveref}  %

\definecolor{colorfirst}{rgb}{.866,.945, 0.831} %
\definecolor{colorsecond}{rgb}{1, 0.98, 0.83} %
\definecolor{colorthird}{rgb}{0.76, 0.87, 0.92} %

\newcommand{\PAR}[1]{\vskip4pt \noindent{\bf #1~}}

\newcommand{\methodname}{View4D\xspace}

\title{View4D: Synchronized Multi-View Video Generation in the Open World}

\author[1,2,*]{Yunzhi~Yan}
\author[1,2,*]{Zhen~Xu}
\author[2]{Haotong~Lin}
\author[2]{\protect\\Yifu~Zhang}
\author[1]{Sida~Peng}
\author[2]{Yi~Jiang}
\author[1,\dagger]{Xiaowei~Zhou}

\affiliation[1]{Zhejiang University}
\affiliation[2]{ByteDance Seed}

\abstract{We present \methodname{}, a generative method that synthesizes synchronized multi-view videos with moving cameras from a single input video.
Video generation models have recently evolved toward the new paradigm of world models, yet they typically generate scenes along a single camera trajectory.
While recent methods explore multi-view video generation in the open world, they remain limited to static cameras. %
To achieve multi-view videos with camera movement, we propose a multi-view attention module that incorporates camera poses as relative positional encodings to ensure cross-view consistency.
We further design an optional geometry-injection module to seamlessly leverage the 3D structures extracted from the input video.
Finally, a hybrid training strategy is introduced to effectively integrate synthetic multi-view videos with real-world images and videos.
Extensive experiments demonstrate that \methodname{} significantly outperforms existing state-of-the-art methods, achieving superior geometric consistency and visual fidelity on complex in-the-wild videos.
Overall, our work marks a crucial step in advancing generative world models—transitioning from single-camera trajectories to synchronized 4D observation under continuous camera motion.
}

\begin{document}

\maketitle
\begingroup
    \renewcommand{\thefootnote}{\fnsymbol{footnote}}
    \footnotetext[1]{Equal contribution.\qquad\textsuperscript{\ensuremath{\dagger}}Corresponding author.}
\endgroup
\begin{figure}[!t]
    \centering
    \includegraphics[width=1\linewidth]{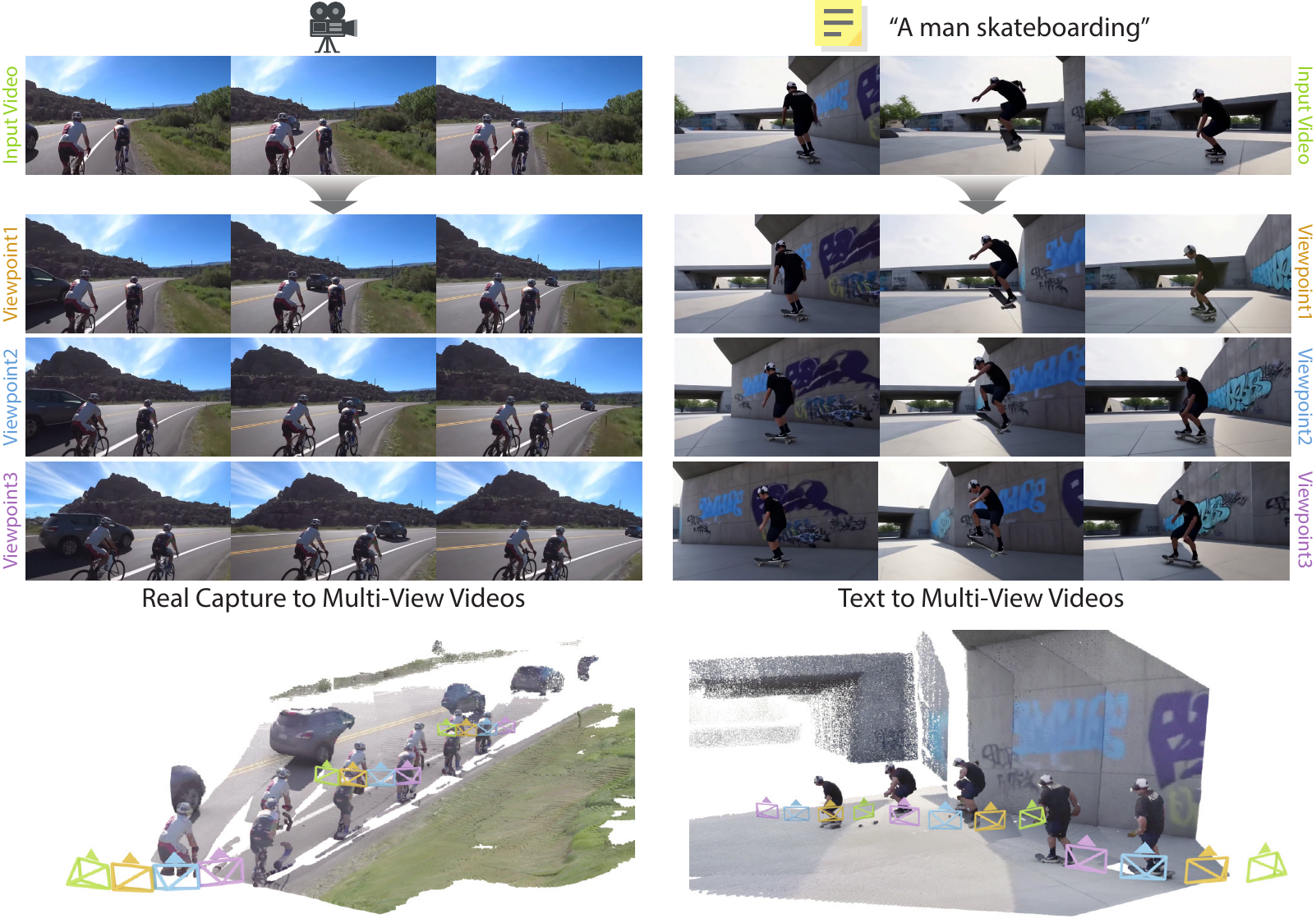}
    \vspace{-1em}
    \caption{
        \methodname enables spatially and temporally consistent multi-view video generation
        with camera motion from real (left) or generated (right) monocular videos.
    }
    \label{fig:teaser}
    \vspace{-1em}
\end{figure}

\section{Introduction}
\label{sec:intro}
\begin{figure*}[t]
    \centering
    \includegraphics[width=1\linewidth]{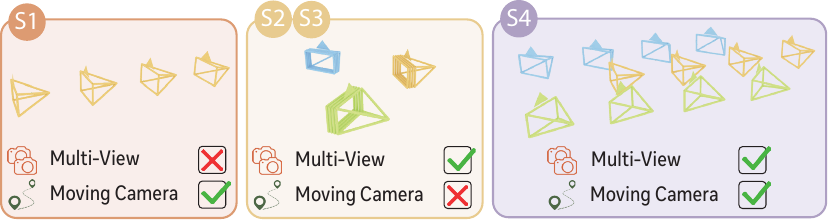}
    \caption{Illustration of video generation paradigms across stages defined in Section~\ref{sec:intro}. While previous methods belong to S1-S3, \methodname takes a step into S4, enabling synchronized multi-view video generation with camera motion in the open world.}
    \label{fig:stage}
    \vspace{-1em}
\end{figure*}

A video captures one slice of a moment, inherently representing a 2D projection of a 4D world along a single camera trajectory. While current video generators~\cite{sora2024, veo3, wan2025, genie3} produce highly realistic results, they are largely limited to generating this single-view slice. The actual moment --- the scene as observed simultaneously from multiple moving viewpoints --- remains unmodeled. We categorize the progression toward generating this complete moment into four stages, each adding a new capability over the previous one:
\begin{enumerate}[label=(S\arabic*), leftmargin=*, itemsep=0pt, topsep=0pt, parsep=0pt, partopsep=0pt]
    \item \textbf{A slice through time}: A controllable video generator redirects the input video given a single camera trajectory~\cite{bai2025recammaster, yu2025trajectorycrafter, yang2026neoverse},
    but can generate only one target trajectory in each inference run.
    \item \textbf{The moment around an object}: Multi-view video generation is introduced, but the output videos are restricted to object-centric setups with static viewpoints~\cite{yao2025sv4d}.
    \item \textbf{The moment across a scene}: Multi-view video generation is extended to open-domain scenes, but the cameras remain static~\cite{wang2025fused, wang20254real, bai2025syncammaster}.
    \item \textbf{The moment in motion}: Synchronized multi-view video generation with moving cameras in arbitrary open-domain scenes, which remains underexplored as shown in Figure~\ref{fig:stage}. %
\end{enumerate}

An alternative paradigm, 4D reconstruction~\cite{mildenhall2020nerf, kerbl20233d, wang2025shape, lei2025mosca, xu20254dgt, lin2026movies}, also targets S4 by lifting the input video into a 4D representation for novel view rendering. However, these methods strictly inherit the blind spots of the input camera, leaving severe artifacts or holes whenever the novel viewpoint extends beyond the original observation.
To overcome this fundamental limitation, we propose the generative framework \textbf{\methodname{}} to achieve S4.
Given a single monocular video or text input, \methodname{} synthesizes synchronized multi-view videos with cameras moving together through arbitrary open-domain scenes as shown in Figure~\ref{fig:teaser}.

To recover the moment rather than a single-view slice, a model must reason across cameras. However, finetuning a pretrained backbone~\cite{wan2025} overwrites the temporal prior learned from large-scale video pretraining.
As a result, \methodname{} freezes the pretrained spatio-temporal attention and instead adds a parallel multi-view attention module.
To enable camera control, we inject the projection matrix of each view as a relative positional encoding~\cite{li2025cameras} inside this module. We find that jointly modeling the multi-view output improves cross-view consistency over predicting each view independently, and the projection-based encoding allows the model to generalize to varying camera configurations at inference.
Moreover, when the input video is paired with per-frame depth estimated by geometry foundation models~\cite{wang2025pi, lin2026depth, wang2025vggt, zhang2025monst3r},
we unproject each depth map into a 3D point cloud and reproject it into every target view.
Then, a lightweight encoder injects the resulting pixel-level condition into the diffusion transformer, further improving alignment with the target cameras.

Training such a model is constrained by limited multi-view data. Currently, no public corpus provides open-domain multi-view videos captured with camera motion.
To bridge this critical data gap, we construct a synchronized multi-view video dataset using synthetic assets rendered in game engines~\cite{unrealengine}, covering diverse scenes and camera trajectories.
We further augment training with multi-view images of static scenes for real appearance and structure
and multi-view videos in the driving domain for real-world dynamics.

In summary, this work makes the following contributions:
\begin{itemize}[leftmargin=*]
    \setlength\itemsep{0em}
    \item We introduce \methodname{}, a novel generative model that synthesizes synchronized multi-view videos with camera motion from a monocular video or text input in open-domain scenes.
    \item We propose a relative-projection multi-view attention with an optional depth-reprojection module, achieving cross-view consistency and generalization across diverse camera configurations.
    \item We design a hybrid training strategy that couples synthetic multi-view videos with real-world multi-view images and videos to leverage synthetic multi-view priors while learning authentic scene dynamics and realistic viewpoint transformations from real data.
    \item Experiments demonstrate that our approach significantly outperforms prior state-of-the-art methods for synchronized multi-view video generation on challenging videos in the open world.
\end{itemize}

\section{Related Work}
\label{sec:related_work}
\subsection{Camera-Controlled Video Generation}
Early works in this direction primarily inject camera information into video models to achieve controllable generation from text or image inputs~\cite{wang2024motionctrl, he2025cameractrl, bahmani2025ac3d, bahmani2025vd3d, yu2024viewcrafter}. Given an input video, prior methods generally fall into two main categories.
The first category relies on game engines to construct synthetic datasets, training models to learn the target distribution conditioned on implicit camera poses~\cite{van2024generative, bai2025recammaster, van2026anyview}. Following this, later methods have progressively enabled temporally aware control~\cite{wang2026bullettime, huang2026spacetimopilot} while exploring alternative representations for camera trajectories~\cite{luo2025camclonemaster}. ~\citet{fu2025plenoptic} extend this paradigm to autoregressive multi-camera video generation based on a memory bank. However, these works produce only a single segment during each forward pass whereas \methodname generates all views jointly in a single forward pass.

The second category constructs explicit geometric information, such as depth maps, from the input video to guide the target view generation~\cite{ren2025gen3c, gu2025diffusion, huang2025voyager, cao2025uni3c, lin2026vista4d}. Current methods typically rely on depth double reprojection or degraded rendering to fine-tune video models on monocular videos~\cite{yu2025trajectorycrafter, yang2026neoverse, lu2026see4d, hu2025ex4dextremeviewpoint4d}. While effective for open-world videos, these methods fail to fully leverage the visual information of the input video during training, and they yield geometrically inconsistent results when extended to multi-view settings. Furthermore, naively extending them to generate multiple views iteratively suffers from severe error accumulation. In this work, we also leverage the explicit geometric information provided by recent geometry foundation models~\cite{wang2025vggt, wang2025pi, lin2026depth, jin2026zipmap, cong2026flow3r} as optional guidance, while directly conditioning on the input video during training and jointly predicting synchronized multi-view videos.

\begin{figure*}[t]
    \centering
    \includegraphics[width=1\linewidth]{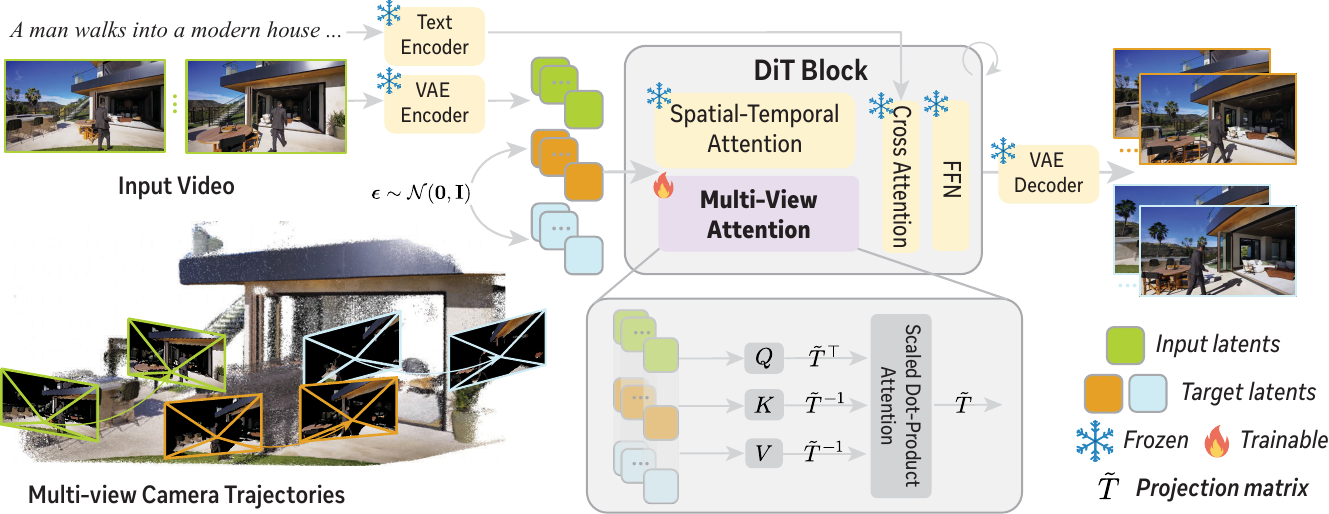}
    \caption{
        \textbf{Overview of \methodname.}
        Given an input video and the multi-view camera trajectories, we combine the input latent with the multi-view target latents and feed them into the diffusion transformer. Within each DiT block, a multi-view attention module aggregates information across the latents at each frame, where the camera trajectory is injected as a relative positional encoding via projection matrices. The model jointly predicts the latents for multiple target views, which are finally decoded into synchronized multi-view videos.
      }
    \label{fig:pipeline}
    \vspace{-4mm}
\end{figure*}

\subsection{Multi-View Video Generation}
In the field of multi-view video generation, early works~\cite{zhang20244diffusion, jiang2024animate3d, li2024vivid, yang2025diffusion, yao2025sv4d} predominantly focus on object-centric domains. While effective for 4D object synthesis, these approaches fail to generalize to open-world scenes with complex backgrounds and multiple dynamic elements.
Recent efforts have extended this task to open-world scenes with more diverse camera configurations by training on augmented monocular videos and synthetic data~\cite{wang20254real, wang2025fused, wu2025cat4d, bai2025syncammaster}. A shared limitation of these methods is that they assume the output viewpoint to be static over time. Directly applying them to videos with camera motion results in geometric distortions and background artifacts.
Although one recent attempt~\cite{kuang2024collaborative} enables multiple camera trajectories, its formulation natively supports only two paired views. Consequently, when conditioned on an input video, it occupies one of the two slots, leaving the model to output only a single target view rather than actual multi-view videos.
In parallel, domain-specific methods have achieved moving multi-view generation for driving scenes~\cite{nvidia2025cosmosdrivedreams, wen2024panacea, hu2023gaia, gao2023magicdrive, wang2024drivedreamer}. However, they are inherently constrained by fixed camera configurations and the necessity of additional conditions like HD maps and 3D boxes. In contrast, our method is designed to generate moving multi-view videos in the open world without additional constraints.

\section{Method}
\label{sec:method}
Given an input video $V_0 \in \mathbb{R}^{F \times C \times H \times W}$ with corresponding text prompt $P$, camera poses $\{T_{0,i}\}_{i=1}^{F}$ and intrinsic matrix $K$,
our goal is to generate $n$ synchronized target videos $\{V_{j}\}_{j=1}^{n}$ with their associated camera poses $\big\{ \{T_{j,i}\}_{i=1}^{F} \big\}_{j=1}^{n}$:
\begin{equation}
    T_{j,i} = T_{0 \to j} \cdot T_{0,i}, \qquad j = 1, \dots, n,\; i = 1, \dots, F,
    \label{eq:rig_decomp}
\end{equation}
where $\{T_{0 \to j}\}_{j=1}^{n}$ is the pre-defined multi-view camera configuration shared across all frames.
The camera parameters $\{T_{0,i}\}_{i=1}^{F}$ and $K$ can be
estimated from the input video by off-the-shelf geometry foundation models~\cite{lin2026depth, wang2025pi}.
We begin by briefly reviewing flow matching-based video generation models in Section~\ref{sec:preliminaries}.
Next, we detail the architecture of \methodname in Sections~\ref{sec:mv_attn} and~\ref{sec:pixel_guidance}.
Finally, we elaborate on the training data construction in Section~\ref{sec:training_data}.

\subsection{Preliminaries}
\label{sec:preliminaries}

Our method is built upon a pretrained text-to-video (T2V) latent diffusion model composed of a causal 3D Variational Autoencoder (VAE) and a Diffusion Transformer (DiT)~\cite{peebles2023scalable}. The 3D VAE encoder compresses a video sequence $\mathbf{x}$ into a lower-dimensional latent $\mathbf{z} = \mathcal{E}(\mathbf{x})$ along both spatial and temporal axes, while the decoder reconstructs the video as $\hat{\mathbf{x}} = \mathcal{D}(\mathbf{z})$.

The DiT operates under the Rectified Flow framework~\cite{liu2022flow, lipman2022flow}, where the forward process constructs a linear path between data and noise:
\begin{equation}
    \mathbf{z}_t = (1 - t)\,\mathbf{z} + t\,\boldsymbol{\epsilon}, \quad \boldsymbol{\epsilon} \sim \mathcal{N}(\mathbf{0}, \mathbf{I}),\; t \in [0, 1].
    \label{eq:forward_process}
\end{equation}
The model is trained to predict the velocity field $\mathbf{v}_\Theta$ via Conditional Flow Matching:
\begin{equation}
    \mathcal{L} = \mathbb{E}_{t,\,\mathbf{z}_0,\,\boldsymbol{\epsilon}} \left\| \mathbf{v}_\Theta(\mathbf{z}_t, t, \mathbf{c}) - (\boldsymbol{\epsilon} - \mathbf{z}) \right\|_2^2,
    \label{eq:cfm_loss}
\end{equation}
where $\mathbf{c}$ denotes the text condition encoded by a T5 text encoder and injected into each DiT block through cross-attention. Each Transformer block sequentially applies spatio-temporal self-attention, cross-attention, and FFN modules.
The self-attention module employs 3D RoPE~\cite{su2021roformer}, which partitions each head's channels into three groups and applies independent rotary embeddings along the temporal, height, and width axes respectively.
During inference, clean latents are recovered from Gaussian noise by numerically integrating the learned velocity field using an ODE solver.

\subsection{Multi-View Attention with Camera Conditioning}
\label{sec:mv_attn}
In this section, our goal is to extend the pretrained text-to-video model to synthesize synchronized multi-view videos.
One direct approach concatenates multi-view tokens along the temporal axis and finetunes the self-attention module.
However, this disrupts the pretrained temporal dynamics and incurs large memory cost as the number of views grows.
Instead, we freeze the pretrained backbone and introduce a parallel attention module
to perform cross-view interaction.

To be specific, we feed the diffusion transformer with the multi-view latent stack $[\mathbf{z}_0, \mathbf{z}_1, \dots, \mathbf{z}_n]$,
where $\mathbf{z}_0 = \mathcal{E}(V_0)$ is the clean latent of the input view
and $\{\mathbf{z}_j\}_{j=1}^{n}$ are the noisy latents of the target views being denoised.
For each transformer block, we add a multi-view attention layer in parallel with the frozen self-attention.
Unlike the base self-attention, which attends within a single view's $f \cdot h \cdot w$ spatio-temporal tokens,
our multi-view attention attends across the $(n+1) \cdot h \cdot w$ tokens of all views at each frame, enabling cross-view feature aggregation. Here $f, h, w$ refer to the latent resolution. The camera poses are sub-sampled from $F$ to $f$ frames to match the latent temporal axis.

We choose to inject per-frame camera information into the multi-view attention as relative position encoding inspired by~\citet{li2025cameras}.
Let $\tilde{T}_{j,i} \in \mathbb{R}^{4 \times 4}$ denote the lifted projection matrix combining the extrinsic $T_{j,i}$ and intrinsic $K$ for view $j$ at frame $i$.
As shown in Figure~\ref{fig:pipeline}, we apply block-diagonal transforms to the query, key, and value tokens of each token group $(j, i)$:
\begin{equation}
    \mathbf{Q}_{j,i} \leftarrow \mathbf{D}_{j,i}^{\top} \mathbf{Q}_{j,i}\, \qquad
    \mathbf{K}_{j,i} \leftarrow \mathbf{D}_{j,i}^{-1} \mathbf{K}_{j,i}\, \qquad
    \mathbf{V}_{j,i} \leftarrow \mathbf{D}_{j,i}^{-1} \mathbf{V}_{j,i}\,
    \label{eq:prope_qkv}
\end{equation}
and map the attention output back via $\mathbf{O}_{j,i} \leftarrow \mathbf{D}_{j,i} \mathbf{O}_{j,i}$.
Here, $\mathbf{D}_{j,i}$ denotes the block-diagonal lifting of $\tilde{T}_{j,i}$ to the attention feature space.  Details of its construction are provided in the supplementary.

Unlike previous approaches that add camera control through learnable encoders~\cite{bai2025recammaster,yao2025sv4d},
our design does not introduce additional learnable parameters.
Moreover, for any two views $j, k \in \{0, \dots, n\}$, the inner product between their tokens at the same frame $i$ depends only on the relative projective relation $\tilde{T}_{j,i}\tilde{T}_{k,i}^{-1}$.
According to Eq.~\eqref{eq:rig_decomp}, the attention computation remains unaffected by the global world coordinate and potential noise in the estimated poses.
Therefore, our conditioning scheme guides the model to capture the underlying geometric logic of the multi-view camera layout, enabling accurate modeling of various camera configurations as shown in Figure~\ref{fig:result}.

\subsection{Explicit Geometric Guidance}
\label{sec:pixel_guidance}
The multi-view attention module described in Section~\ref{sec:mv_attn} enables
multi-view video synthesis through an implicit geometric signal.
Orthogonal to this, the geometry foundation models used at the beginning of
Section~\ref{sec:method} to estimate camera parameters also produce per-frame depth $D_0 \in \mathbb{R}^{F \times H \times W}$ with confidence
$C_0 \in \mathbb{R}^{F \times H \times W}$, which serve as a readily available explicit geometric cue.

To apply this cue to each target view, we first lift $D_0$ into per-frame 3D point clouds and perform bilinear point splatting onto view $j$ using the relative transformation $T_{0 \to j}$,
yielding per-view warped frames $\hat{V}_j$ and masks $M_j$.
More details about the warping procedure can be found in the supplementary.
We then encode $\hat{V}_j$ into the latent space via the frozen VAE encoder $\mathcal{E}$ to obtain
$\hat{\mathbf{z}}_j$ and downsample $M_j$ to the
corresponding latent resolution to obtain $\bar{\mathbf{m}}_j$.
For each target view $j = 1, \dots, n$, we pass the concatenation $[\hat{\mathbf{z}}_j,
\bar{\mathbf{m}}_j]$ through a trainable lightweight encoder $\mathcal{G}$ and add the result to the corresponding multi-view video latent $\mathbf{z}_j$ at the input of the diffusion transformer:
\begin{equation}
  \mathbf{z}_j \leftarrow \mathbf{z}_j + \mathcal{G}([\hat{\mathbf{z}}_j, \bar{\mathbf{m}}_j]),
\quad j = 1, \dots, n.
  \label{eq:guidance_inject}
\end{equation}

In comparison with previous works that rely solely on geometric conditions as
input~\cite{yu2025trajectorycrafter, yang2026neoverse, hu2025ex4dextremeviewpoint4d,
lu2026see4d} during training, our model accepts both the input video and geometric guidance.
This encourages the model to better preserve appearance details and generate scene-consistent
content in regions not covered by the guidance signal.
In practice, we treat the explicit geometric guidance as an optional input to the multi-view attention module and randomly drop it during training, so that inference remains valid with or without depth.
This ensures that the model learns to perform view synthesis from camera
poses alone, while being able to further improve view transformation accuracy
when the geometric guidance is available.

\subsection{Training Data}
\label{sec:training_data}

\PAR{Training dataset.}
The scarcity of multi-view videos with camera motion for open-world scenes is
a key obstacle to training \methodname. To address this, we construct a
synchronized multi-view video dataset by rendering diverse dynamic scenes
with various camera trajectories using real-time rendering engines. More details about the constructed multi-view video dataset can be found in the supplementary.
To improve camera configuration diversity and reinforce multi-view geometric constraints, we incorporate multi-view images as data augmentation by treating each image as a single-frame video.
Finally, we include a real multi-view video dataset from the driving domain to further enhance authentic dynamics.

\PAR{Scale alignment.}
Consistent scene scale across different training datasets is important to avoid
ambiguity in camera pose conditioning. Our rendered multi-view videos and real-world driving video are at metric scale, whereas the camera poses of multi-view images estimated by
COLMAP~\cite{schoenberger2016sfm} are scale-ambiguous. To resolve this, we run Depth Anything 3~\cite{lin2026depth} on a sparse set of keyframes with the corresponding poses as conditions and recover a Sim(3) transformation, thereby aligning all poses to the metric scale.
We apply an analogous alignment to the depth used for geometric guidance in Section~\ref{sec:pixel_guidance}. On multi-view images, we apply the scale of the recovered Sim(3) transformation to the estimated depth. On the rendered multi-view videos, we run Pi3~\cite{wang2025pi} with the ground-truth poses as input and recover a scale factor by aligning the predicted and ground-truth trajectories.
For the real-world driving video, geometric guidance is omitted during training.

\section{Experiments}
\label{sec:experiments}

\subsection{Experiment Setup}
\label{sec:experiment_setup}
\PAR{Implementation details. }
We build our model upon Wan2.1-T2V-14B~\cite{wan2025}. The multi-view attention is added to the first 30 of the 40 diffusion transformer blocks. The total number of trainable parameters is around 3B. During training, the model takes one view as input and jointly predicts $n$ target views.
We train our model for 20,000 steps with a batch size of 32. We use the AdamW optimizer~\cite{loshchilov2018decoupled} with a learning rate of $5 \times 10^{-5}$ and a weight decay of $1 \times 10^{-2}$. The output layer of multi-view attention and guidance encoder are zero-initialized following~\citet{zhang2023adding}. The text prompt and geometric guidance are independently dropped with probabilities of 20\% and 50\%, respectively. To stabilize training, we introduce a progressive view sampling strategy inspired by~\cite{bai2025syncammaster}. Specifically, we sort target views by their distance to the input view and linearly expand the sampling window from adjacent views to the full range as training progresses.

\PAR{Evaluation setup. }
To evaluate the performance of \methodname in open-domain scenarios, we randomly select 125 video clips with 49 frames from the Internet.
The input poses, intrinsics, and depth maps are estimated using Pi3~\cite{wang2025pi}.
When geometric guidance is utilized, we recover the metric scale by aligning the input depth maps with the corresponding depth maps estimated by Depth Anything 3~\cite{lin2026depth}.
We denote our models without and with geometric guidance as \textbf{Ours} and \textbf{Ours w/ guid.}, respectively.
We create target views by iteratively rotating and translating the input camera poses, and infer with 3 target views per sequence, resulting in 375 videos in total.
We evaluate our model across two principal dimensions: cross-time temporal quality and cross-view spatial consistency.
Cross-time metrics include FVD and KVD for visual fidelity, and RotErr-F/TransErr-F for single-view camera accuracy~\cite{he2025cameractrl}.
Cross-view metrics include RotErr-V/TransErr-V for multi-view camera accuracy, MET3R~\cite{asim25met3r} for multi-view consistency.
To assess pixel-level alignment, since no ground truth is available, we additionally predict per-frame depths and calculate the masked reprojection quality between each pair of views, denoted as PSNR-m and SSIM-m.
The pose and depth for the above metrics are evaluated using Pi3~\cite{wang2025pi}.
We provide more details about the metric calculation and results evaluated with different geometry estimators in the supplementary.

\PAR{Baselines.} We adapt several recent state-of-the-art camera-controlled video generation methods for our multi-view synthesis task:
(1) \textbf{TrajectoryCrafter}~\cite{yu2025trajectorycrafter} redirects camera trajectories using point cloud conditioning. We apply it to generate each target view independently.
(2) \textbf{Neoverse}~\cite{yang2026neoverse} synthesizes novel views based on degraded renderings from 4D Gaussian Splatting. To evaluate error accumulation in multi-view scenarios, we additionally implement an iterative generation variant, denoted as \textbf{Neoverse w/ iter.}.
(3) \textbf{ReCamMaster}~\cite{bai2025recammaster} generates videos conditioned on target camera poses. Following~\cite{wang2025fused}, we design the trajectory to transition to the target view in the first part of the sequence before generating the target motion.
(4) \textbf{SynCamMaster}~\cite{bai2025syncammaster} is originally designed for text-driven multi-view generation. To support monocular video inputs, we reimplement a variant following their methodology, utilizing the first viewpoint as the reference condition.
We do not make comparisons with CAT4D~\cite{wu2025cat4d}, 4Real-Video~\cite{wang20254real} and 4Real-Video-V2~\cite{wang2025fused} since they provide neither the source code nor the pretrained models.

\begin{table*}[t]
\centering
\caption{\textbf{Quantitative comparison with state-of-the-art methods.} The metrics are grouped into cross-view and cross-time. The best performance is in \textbf{boldface}, while the second is \underline{underlined}.}
\label{tab:main_comparison}
\resizebox{\linewidth}{!}{%
    \begin{tabular}{lccccccccc}
    \toprule
    \multirow{2}{*}{Method} & \multicolumn{4}{c}{Cross-Time} & \multicolumn{5}{c}{Cross-View} \\
    \cmidrule(lr){2-5} \cmidrule(lr){6-10}
    & FVD$\downarrow$ & KVD$\downarrow$ & RotErr-F$\downarrow$ & TransErr-F$\downarrow$ & RotErr-V$\downarrow$ & TransErr-V$\downarrow$ & PSNR-m$\uparrow$ & SSIM-m$\uparrow$ & MET3R $\downarrow$ \\
    \midrule
    ReCamMaster~\cite{bai2025recammaster}       & 271.20 & 0.32 & 3.60 & 1410.34 & 0.54 & 2.28 & 13.48 & 0.317 & 0.197 \\
    TrajectoryCrafter~\cite{yu2025trajectorycrafter}  & 226.27 & \textbf{0.20} & 0.66 & 43.13   & \underline{0.09} & 0.31 & 14.49 & 0.335 & 0.162 \\
    SynCamMaster~\cite{bai2025syncammaster}       & 405.09 & 0.53 & 1.49 & 321.55  & 0.78 & 0.93 & 12.93 & 0.308 & 0.106 \\
    NeoVerse~\cite{yang2026neoverse}           & 236.85 & 0.25 & 0.71 & 224.09  & 0.13 & 0.69 & 14.33 & 0.342 & 0.179 \\
    NeoVerse w/ iter.~\cite{yang2026neoverse}        & 260.97 & 0.28 & 0.88 & 95.52   & 0.20 & 1.74 & 13.21 & 0.285 & 0.151 \\
    \midrule
    Ours               & \textbf{215.27} & \underline{0.21} & \textbf{0.32} & \underline{14.50} & 0.11 & \underline{0.08} & \underline{17.67} & \underline{0.440} & \textbf{0.092} \\
    Ours w/ guid.   & \underline{216.22} & \underline{0.21} & \underline{0.36} & \textbf{8.67} & \textbf{0.05} & \textbf{0.06} & \textbf{18.90} & \textbf{0.487} & \underline{0.095} \\

    \bottomrule
    \end{tabular}
}

\vspace{-0.5em}
\end{table*}

\begin{table}[t]
    \centering
    \caption{\textbf{Human user study against state-of-the-art methods.} View4D is the most preferred method for both video quality and view consistency. The NeoVerse column combines votes for the original and iterative versions.}
    \label{tab:user_study}
    \resizebox{0.88\linewidth}{!}{
        \begin{tabular}{lccccc}
            \toprule
            Criterion
            & Ours
            & NeoVerse~\cite{yang2026neoverse}
            & SynCamMaster~\cite{bai2025syncammaster}
            & ReCamMaster~\cite{bai2025recammaster}
            & TrajectoryCrafter~\cite{yu2025trajectorycrafter} \\
            \midrule
            Video Quality
            & \textbf{71.0\%}
            & 11.0\%
            & 13.0\%
            & 4.0\%
            & 1.0\% \\
            View Consistency
            & \textbf{72.0\%}
            & 13.0\%
            & 11.0\%
            & 4.0\%
            & 0.0\% \\
            \bottomrule
        \end{tabular}
    }
\vspace{-1.0em}
\end{table}

\begin{figure*}[t]
    \centering
    \includegraphics[width=1\linewidth]{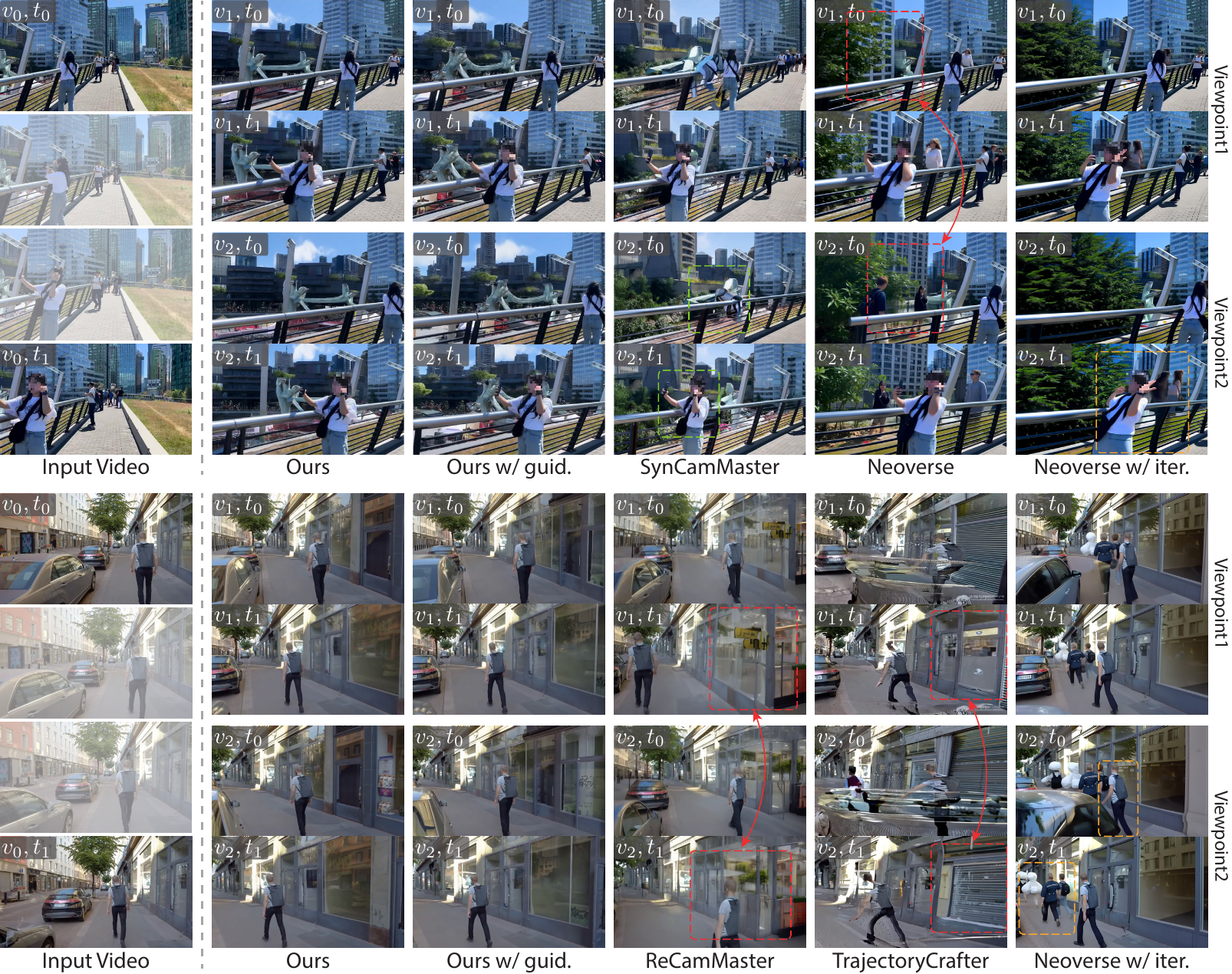}
    \vspace{-1.5em}
    \caption{\textbf{Qualitative comparisons with state-of-the-art methods.} We visualize two frames ($t_0$, $t_1$) of two target views ($v_1$, $v_2$) relative to the input video $v_0$ shown in the left column. While previous methods suffer from structural distortions and spatio-temporal inconsistencies, our approach generates high-fidelity target views with precise spatio-temporal alignment.}
    \label{fig:comparison}
    \vspace{-1em}
\end{figure*}

\subsection{Comparison Results}
\label{sec:comparison_results}
\PAR{Qualitative comparison.}
We present qualitative comparisons in Figure~\ref{fig:comparison}.
Our method synthesizes high-fidelity multi-view videos that faithfully preserve the dynamic trajectory and appearance details of the input video. Furthermore, it accurately hallucinates consistent content for disoccluded regions while strictly adhering to the specified multi-view camera configurations.
In contrast, previous single-view video generation methods~\cite{bai2025recammaster, yu2025trajectorycrafter, yang2026neoverse} suffer from blurry results and spatial distortions when applied to real-world videos with large camera motion, often exhibiting severe cross-view inconsistencies in disoccluded regions as highlighted in red boxes.
While naive iterative extensions can produce marginally more consistent backgrounds, the inherent error accumulation inevitably leads to severe condition degradation. The model progressively loses track of the original input video, culminating in the hallucination of non-existent large-scale artifacts and severe structural distortions of the foreground subjects as highlighted in orange boxes.
Although SynCamMaster~\cite{bai2025syncammaster} can produce multi-view consistent results, it struggles to handle input videos with camera motion, exhibiting pronounced temporal inconsistencies as highlighted in green boxes. We present more visualizations on our project page.

\PAR{Quantitative comparison}
Table~\ref{tab:main_comparison} demonstrates that our method outperforms all baselines in both cross-time and cross-view consistencies.
Specifically, ReCamMaster~\cite{bai2025recammaster} struggles to follow the target camera trajectory when it deviates substantially from the trajectory distribution of its training data, which is evidenced by its significantly higher cross-time camera pose errors.
While TrajectoryCrafter~\cite{yu2025trajectorycrafter} and Neoverse~\cite{yang2026neoverse} achieve better camera alignment due to explicit conditioning signals, their generated results still lack multi-view consistency. Notably, the naive iterative generation (NeoVerse w/ iter.) fails to yield noticeable improvements in cross-view metrics due to severe error accumulation.
Compared to these single-view baselines, SynCamMaster~\cite{bai2025syncammaster} maintains much better multi-view consistency. However, its temporal coherence degrades dramatically when handling input videos with camera motion, as indicated by its inferior video quality scores.

\PAR{User study}
To further validate the effectiveness of \methodname, we conduct a human study assessing two dimensions: video quality and cross-view consistency. Specifically, we invite 10 participants to indicate their preferred method along each dimension across 10 videos randomly sampled from the evaluation set. As illustrated in Table~\ref{tab:user_study}, the majority of participants rated our results as the best in both video quality (over 71.0\%) and cross-view consistency (over 72.0\%), highlighting the clear advantage of \methodname over the baselines.

\begin{table}[t]
    \centering
    \caption{\textbf{Ablation study on the design choice of \methodname.} The best performance is in \textbf{boldface}, while the second is \underline{underlined}.}
    \resizebox{0.9\linewidth}{!}{
        \begin{tabular}{@{}l ccccccc@{}}
        \toprule
        Method & FVD$\downarrow$ & KVD$\downarrow$ & RotErr-V $\downarrow$ & TransErr-V $\downarrow$ & PSNR-m $\uparrow$ & SSIM-m $\uparrow$ & MET3R $\downarrow$\\
        \midrule
        Ours                        & \textbf{215.27} & \textbf{0.21} & \textbf{0.11} & \textbf{0.08} & \textbf{17.67} & \textbf{0.440} & \underline{0.092} \\
        \midrule
        Ours w/o MV-V               & 222.39 & 0.23 & \underline{0.12} & \textbf{0.08} & \underline{17.29} & \underline{0.423} & 0.094 \\
        Ours w/o MV-I               & 220.35 & \underline{0.22} & 0.15 & 0.12 & 16.71 & 0.407 & 0.093 \\
        \midrule
        Ours w/ Cam Enc.             & 230.74 & 0.24 & 0.53 & 0.60 & 13.76 & 0.352 & 0.096 \\
        \midrule
        Single-View                 & \underline{218.36} & \underline{0.22} & 0.16 & \underline{0.11} & 15.79 & 0.392 & 0.122 \\
        Single-View w/ iter.        & 238.85 & 0.24 & 0.21 & \underline{0.11} & 15.73 & 0.399 & \textbf{0.087} \\
        \bottomrule
        \end{tabular}
    }
    \label{tab:ablation_xview}
\end{table}

\begin{figure*}[t]
    \centering
    \includegraphics[width=1\linewidth]{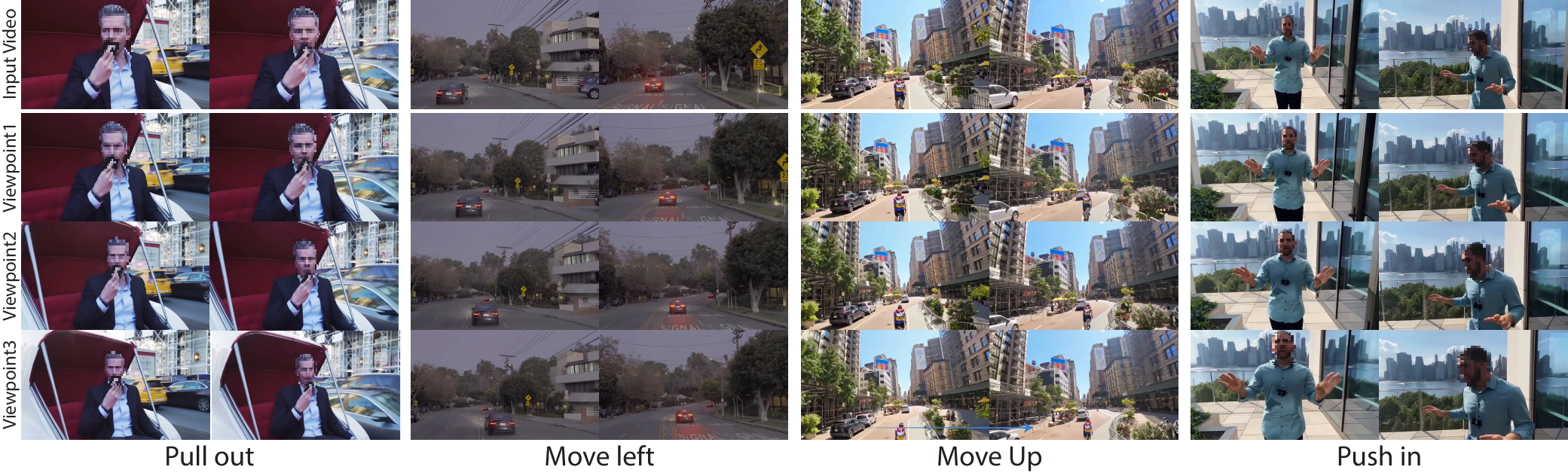}
    \vspace{-1.5em}
    \caption{\textbf{More multi-view videos generation results.} Our method supports generating videos under diverse multi-view camera configurations.}
    \label{fig:result}
    \vspace{-0.5em}
\end{figure*}

\subsection{Ablation and Analysis}

\label{sec:ablation_analysis}
We validate our framework design choices across the following aspects. For all variants in Table~\ref{tab:ablation_xview}, the geometric guidance is dropped to ensure a fair comparison.

\PAR{Camera pose conditioning.}
We compare our relative positional encoding against the learnable camera encoder utilized in previous works~\cite{bai2025recammaster, bai2025syncammaster} (Ours w/ Cam Enc.). As indicated by the noticeable degradation in cross-view metrics in Table~\ref{tab:ablation_xview}, the conventional camera encoder inherently struggles with multi-view consistency.
We further provide more results in Figure~\ref{fig:result}. Thanks to the camera conditioning with relative positional encoding, our method can be applied to diverse multi-view camera configurations in open world video even \textbf{without} explicit geometric guidance, unlocking new potentials for a wide range of downstream applications.

\PAR{Effect of geometric guidance.}
We compare Ours (without guidance) and Ours w/ guid. in Table~\ref{tab:main_comparison}. Injecting explicit geometric guidance improves multi-view consistency; the slight FVD/KVD increase reflects an expected trade-off of generative freedom for spatial precision (PSNR-m, SSIM-m). As illustrated in Figure~\ref{fig:comparison}, both variants generate consistent multi-view videos. When the explicit condition is available, our model anchors spatial locations using the injected guidance while maintaining cross-view consistency via the multi-view attention module.

\begin{figure*}[t]
    \centering
    \includegraphics[width=1\linewidth]{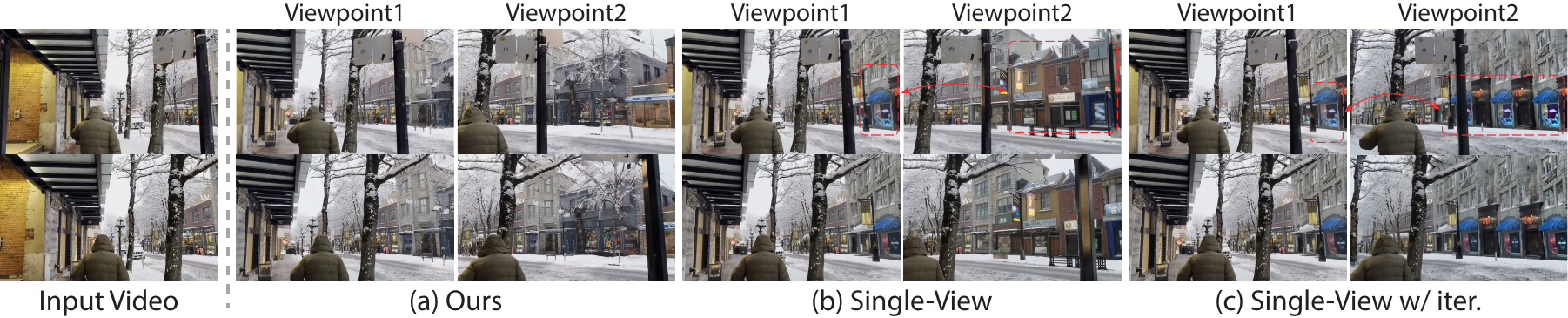}
    \caption{
        \textbf{Ablation study on multi-view joint prediction.} Independent single-view generation results in multi-view inconsistency. The iterative version merely replicates existing patterns in unseen regions, failing to synthesize plausible novel structures due to the absence of cross-view interaction.
    }
    \label{fig:ablation_single_view}
\end{figure*}

\begin{figure*}[t]
  \centering
  \includegraphics[width=1\linewidth]{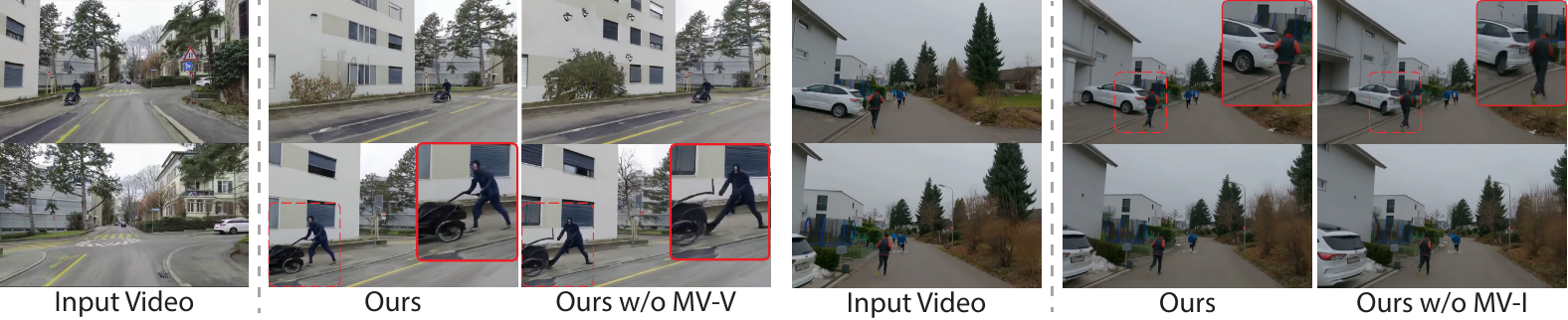}
  \caption{\textbf{Ablation study on dataset augmentation.} Training with real multi-view videos enhances the ability to generate realistic dynamic content and training with real multi-view images helps the model better preserve fine-grained geometric coherence.}
  \label{fig:ablation_dataset}
\end{figure*}

\PAR{Multi-view joint prediction.}
To study the effect of multi-view prediction on cross-view consistency, we train a variant that predicts only one target view at a time (Single-View). As illustrated in Figure~\ref{fig:ablation_single_view}(b), the generated multi-view videos lack geometric coherence, which is quantitatively reflected by the low cross-view scores in Table~\ref{tab:ablation_xview}. Additionally, we implement an iterative version (Single-View w/ iter.). We observe that this variant tends to hallucinate repeated contents in unseen regions, as shown in Figure~\ref{fig:ablation_single_view}(c). While this leads to better semantic consistency, as evidenced by the MET3R score (which calculates the similarity of DINO features), the method fails to accurately capture the cross-view camera layout, resulting in even poorer camera pose accuracy.

\PAR{Dataset augmentation.}
We study the effect of our joint training strategy by dropping individual real-world datasets. As shown in Figure~\ref{fig:ablation_dataset}, omitting real-world multi-view videos (Ours w/o MV-V) impairs the generation of dynamic content, resulting in artifacts and unnatural motions. Meanwhile, removing real-world multi-view images (Ours w/o MV-I) weakens the geometric coherence across synthesized views, resulting in prominent spatial artifacts and a corresponding drop in multi-view pose accuracy as shown in Table~\ref{tab:ablation_xview}.

\section{Conclusion}
\label{sec:conclusion}
This paper introduced \methodname{}, a novel generative model for synthesizing synchronized multi-view videos with moving cameras in the open world. Our approach is built upon implicit projection-matrix conditioning, coupled with optional explicit geometric guidance. Empowered by a hybrid training strategy that fuses synthetic geometric priors with real-world dynamics, \methodname{} achieves unprecedented cross-view consistency and high-quality generation. Extensive experiments validate its effectiveness, unlocking new possibilities for various real-world applications. We hope that \methodname inspires further exploration of generative world models that go beyond single-camera observation, toward a more complete spatiotemporal understanding of dynamic environments.

\clearpage

{
\bibliographystyle{plainnat}
\bibliography{main}\label{sec:bib}
}

\newpage

\appendix
\section{More Implementation Details}
\label{sec:more_implementation_details}

\subsection{Block-diagonal Camera Pose Transform}
In this section, we provide implementation details for the camera-conditioning scheme introduced in Section~\ref{sec:mv_attn}. Let \(d_l\) and \(d_t\) denote the dimensionalities of the spatial and temporal channel subspaces, respectively, within each multi-view attention head. The transformation matrix $\mathbf{D}_{j, i}$ associated with token group \((j,i)\) and projection matrix $\tilde{T}_{j,i}$ is defined as:
\begin{align}
\mathbf{D}_{j, i}
&=
\begin{bmatrix}
\mathbf{D}_{j,i}^{\mathrm{RoPE}} & \mathbf{0} \\
\mathbf{0} & \mathbf{D}_{j,i}^{\mathrm{Proj}}
\end{bmatrix},
\\[4pt]
\mathbf{D}_{j,i}^{\mathrm{Proj}}
&=
\mathbf{I}_{d_t/4}\otimes\tilde{T}_{j,i}
\in
\mathbb{R}^{d_t \times d_t},
\end{align}

where \(\otimes\) denotes the Kronecker product, and
\(\mathbf{D}_{j,i}^{\mathrm{RoPE}}\in\mathbb{R}^{d_l\times d_l}\)
denotes the 2D RoPE transformation applied to the spatial channel subspace.
In practice, we initialize the multi-view attention module from the pretrained spatio-temporal attention module~\cite{wan2025}. We retain its spatial RoPE components and replace the temporal RoPE component with the camera projection transformation.

\subsection{Geometric Construction}
We provide additional details on how the explicit geometric guidance ($\hat{V}_j$, $M_j$) introduced in Section~\ref{sec:pixel_guidance} is constructed for each target view $j$
given the estimated depth $D_{0,i}$ with confidence $C_{0,i}$.

Before performing depth warping, we propose two strategies to filter out unreliable regions of the depth map.
First, we employ confidence filtering to discard unreliable depth estimates in low-texture or out-of-distribution regions, retaining only pixels with $C_{0,i}(p) > \tau$. Second, we introduce a mesh-based occlusion masking strategy inspired by Lyra~\cite{bahmani2026lyra}. Specifically, we build a triangle mesh on the image grid, with each patch contributing two triangles. For each target view, we ray-trace from the target camera through this mesh to determine the closest visible surface at each target pixel. Splatted points whose depth $d_p$ lies behind the traced mesh depth $d_m$ by more than a tolerance $d$ are masked out. We set $\tau = 0.2$ and $d = 0.02$ meters in all experiments.

After the filtering process, the depth is forward-warped to each target view $j$ via bilinear point splatting, using the relative camera transformation $T_{0\to j}$ and the recovered intrinsic $K$. This produces a warped RGB frame $\hat{V}_{j,i}$ together with a binary mask $M_{j,i}$ that combines the aforementioned confidence and occlusion filters.

\subsection{Guidance Encoder}
The guidance encoder contains four 3D convolutional layers. The input has 20 channels, the three intermediate layers have a hidden dimension of 1024, and the output has 5120 channels to match the backbone's feature dimension. The first three layers use a 1×1×1 kernel, while the last layer uses a 1×2×2 kernel to downsample the guidance to the same spatial resolution as the video latents.

\subsection{Training and Inference}
We jointly train our model on three distinct multi-view data sources: our rendered multi-view videos, real multi-view images, and real multi-view videos, with sampling weights of 1.0, 0.2, and 0.2, respectively. The number of target views $n$ is set to 3, 7, and 2, respectively.
Across all datasets, the spatial resolution is set to $480 \times 832$, and the text prompt for each clip is obtained using Qwen2.5-VL~\cite{bai2025qwen25vltechnicalreport}.
During training, we adopt the Fully Sharded Data Parallel (FSDP) strategy for the DiT and text encoder to reduce memory cost. %
The model is trained for 20,000 steps on 32 GPUs.

During inference, we set the number of inference steps to 50 and the classifier-free guidance~\cite{ho2022classifier} scale to 5.0.
In fact, we adopt Ulysses-style sequence parallelism~\cite{jacobs2023deepspeedulyssesoptimizationsenabling} along the attention-head dimension across multiple GPUs to accelerate inference.
Since we keep the pretrained spatio-temporal attention frozen, \methodname can generate results with an arbitrary number of frames supported by the base model. Thanks to the multi-view attention with the relative camera projection matrix as condition, \methodname can generate multi-view videos with \textbf{various numbers of target views}.
We provide deeper analysis on cross-view accuracy and computation cost in Section~\ref{sec:additional_experiments}.
More visual results with different numbers of views can be found on our project page.

\section{Training Dataset}
\begin{figure*}[t]
    \centering
    \includegraphics[width=1\linewidth]{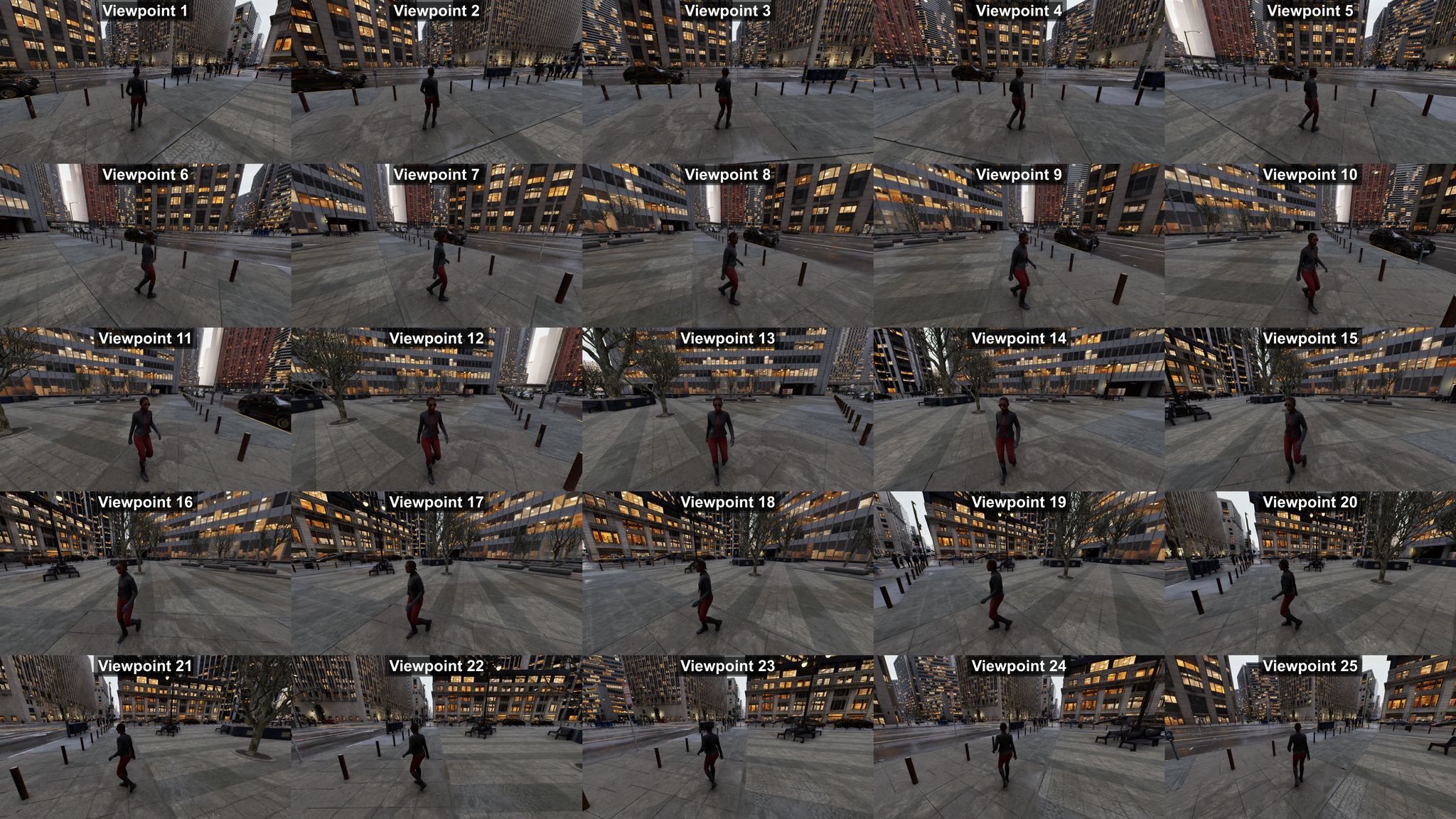}
    \vspace{-1.5em}
    \caption{\textbf{Visual example of our training data.} We visualize synchronized multi-view observations at a single time step from one training sequence.}
    \label{fig:dataset_example}
\end{figure*}

We provide details about the composition and construction of our rendered multi-view videos below.
A visual example of the dataset is shown in Figure~\ref{fig:dataset_example} for better understanding.

\PAR{Composition.}
We characterize the composition of the training data from three aspects:

\begin{enumerate}[leftmargin=*, itemsep=0pt, topsep=0pt, parsep=0pt, partopsep=0pt]
    \item 3D Environment. The scenes cover diverse indoor and outdoor settings, including urban and residential areas, highways, industrial zones, parks, beaches, rooms, corridors, stairways, and garages. They range from open outdoor areas to confined indoor spaces and contain large depth variations, occlusions, reflective surfaces, and indoor–outdoor transitions. They also vary in illumination, weather conditions, object density, and environmental content such as buildings, vegetation, furniture, and street facilities.
    \item Character. The scenes contain human characters with varied appearances, clothing, and spatial distributions. Depending on the scene and viewpoint, characters may appear as primary foreground subjects or background actors.
    \item Animation. The scenes contain various character motion patterns, including idle behavior, walking, running, and turning.
\end{enumerate}

\PAR{Construction.}
The training data are rendered and collected using Unreal Engine (UE). For each sequence, the multi-view cameras are uniformly placed along a horizontal circle and oriented either inward (third-person viewpoint) or outward (first-person viewpoint), with the radius randomly sampled from 2.00 to 9.00 m or from 0.50 to 1.00 m, respectively, and the field of view sampled from 50° to 100°. Over time, the multi-view cameras move together in the horizontal plane, following trajectories with varying speeds, turns, pauses, and direction changes. For the raw data, we capture 25 views uniformly covering a full 360°.

During rendering, temporal anti-aliasing (TAA) effects are disabled to avoid temporal smearing and ghosting artifacts, and RGB frames are streamed directly to FFmpeg for video encoding, with the corresponding camera parameters recorded synchronously for each frame. For training of \methodname, we select 9 views spanning a 120° range, with the middle view chosen as the input view and the remaining eight views serving as candidate target views.
In total, the constructed dataset contains 3,410 source sequences and 64,787 training clips. Each source sequence consists of 500 frames captured at 25 fps with a resolution of 720 × 1280, and each training clip contains 25 frames.

\PAR{Discussion with existing datasets.}
There exist datasets containing synchronized dynamic scenes captured by moving cameras~\cite{bai2025recammaster,jiang2026syn4d}.
However, they define camera motion relative to a fixed point in 3D space, while object motion mainly occurs in place.
In contrast, camera and object motion in in-the-wild videos are not subject to these restrictions. Below, we compare our dataset with these datasets in these two respects.
\begin{enumerate}[leftmargin=*, itemsep=0pt, topsep=0pt, parsep=0pt, partopsep=0pt]
    \item \textbf{Camera motion.} Existing datasets mainly define camera trajectories under object-centric spherical coordinates. MultiCamVideo~\cite{bai2025recammaster} samples start positions within a character-centered hemisphere and sets camera movement relative to the distance to the center. Syn4D~\cite{jiang2026syn4d} defines the starting and ending camera positions in spherical coordinates around a reference center. In contrast, our cameras move through the scene without being anchored to a fixed reference point.
    \item \textbf{Object motion.} Existing datasets mainly feature in-place object motion with limited global displacement. In contrast, our dataset also includes many dynamic objects moving through the scene, such as characters walking and running.
\end{enumerate}
To demonstrate the added value of our dataset, we conduct a controlled ablation by replacing it with MultiCamVideo while keeping the model and training conditions unchanged (Ours w/ MultiCamVideo in Table~\ref{tab:performance_gain}). Our dataset improves both visual quality and cross-view consistency.

\begin{figure*}[t]
    \centering
    \includegraphics[width=1\linewidth]{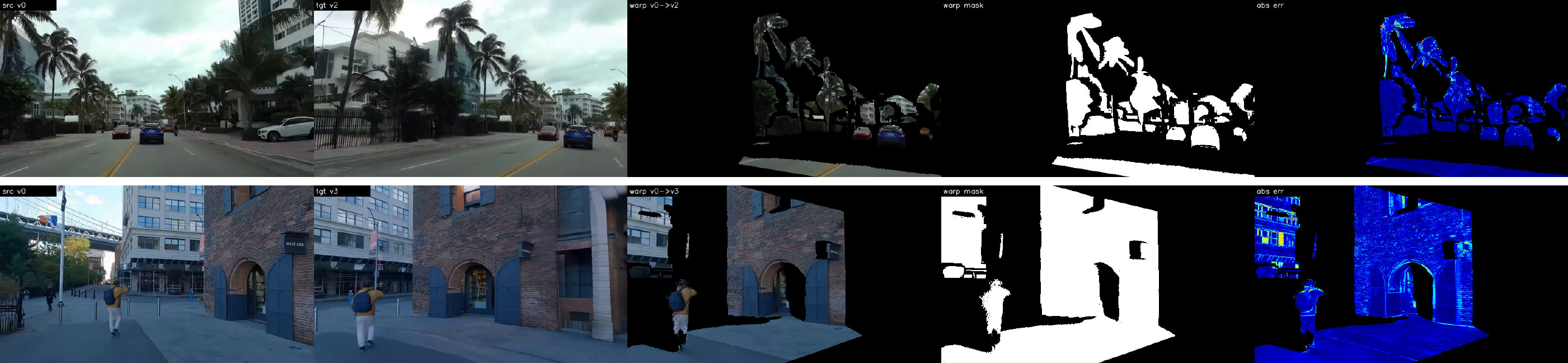}
    \vspace{-1.5em}
    \caption{\textbf{Visualization of the depth-based warping process for pixel-level evaluation.} From left to right: (a) the source view, (b) the target view, (c) the forward-warped image from the source to the target camera via bilinear point splatting, (d) the binary validity mask combining confidence and mesh-based occlusion filtering, and (e) the absolute error map.}
    \label{fig:warp_visualization}
\end{figure*}

\section{Evaluation Details}
\label{sec:evaluation_details}
We evaluate \methodname at the same resolution used during training. Details of metrics, baselines and the evaluation setup are provided below.

\subsection{Camera Pose Error}
\label{subsec:pose_err}

Given a set of ground-truth camera poses $\{\mathbf{R}_{gt}^k, \mathbf{T}_{gt}^k\}_{k=1}^{K}$ and predicted poses $\{\mathbf{R}_{pred}^k, \mathbf{T}_{pred}^k\}_{k=1}^{K}$, the rotation and translation errors are calculated as:

\begin{equation}
\text{RotErr} = \sum_{k=1}^{K} \arccos \frac{\text{tr}\big(\mathbf{R}_{gt}^k \mathbf{R}_{pred}^{k\top}\big) - 1}{2}, \quad
\text{TransErr} = \sum_{k=1}^{K} \big\| \mathbf{T}_{gt}^k - \mathbf{T}_{pred}^k \big\|_2^2,
\label{eq:pose_error}
\end{equation}

where $\text{tr}(\cdot)$ denotes the matrix trace. We report the rotation error in radians. In our experiments, we first align the translation scale of cameras estimated by the pose estimator with the input cameras before computing the translation error.

For \textbf{cross-time} accuracy RotErr-F/TransErr-F, we run Pi3~\cite{wang2025pi} on each of the $n$ generated single-view videos to recover its per-frame trajectory ($K{=}F$). For \textbf{cross-view} accuracy RotErr-V/TransErr-V, we feed the $n{+}1$ views at each frame jointly to Pi3 and recover the per-frame multi-view camera configuration ($K{=}n{+}1$).

\subsection{Pixel-level Fidelity}
\label{subsec:pix_err}
For each set of multi-view frames at timestep $i$ with camera poses $\{T_{j,i}\}_{j=0}^{n}$ and intrinsic $K$, we jointly run Pi3~\cite{wang2025pi} to obtain per-pixel depth and confidence maps.
The camera poses and intrinsic serve as conditioning signals for geometry estimation in Pi3 and are later used for depth reprojection.
We employ the same depth-based warping algorithm used for our geometric guidance construction. Specifically, for each pair $(j_p, j_q)$, where $p,q\in\{0,\ldots,n\}$ and $p\neq q$, we forward-warp the view $j_p$ into the camera of view $j_q$ using bilinear point splatting, applying the same confidence and mesh-based occlusion filters as described in Section~\ref{sec:more_implementation_details}.
PSNR and SSIM are then computed within the masked region.
Figure~\ref{fig:warp_visualization} shows examples with corresponding error maps.
Our method achieves the best PSNR-m and SSIM-m scores in Table~\ref{tab:main_comparison}, while maintaining the highest valid-mask coverage
(36.9\%, compared with 31.3\% for Neoverse w/ iter., 33.1\% for Neoverse, 34.4\% for SynCamMaster, 29.4\% for ReCamMaster, and 34.8\% for TrajectoryCrafter).

\subsection{Baselines}
\label{subsec:baseline}
For TrajectoryCrafter~\cite{yu2025trajectorycrafter} and Neoverse~\cite{yang2026neoverse}, we align their estimated explicit point clouds or Gaussian primitives to the scale of the input camera poses. Since Neoverse generates novel views by completing degraded renderings from 4D Gaussian Splatting with a video diffusion model, it can be viewed as an enhanced version of 4D reconstruction methods. As demonstrated in their paper, the 4D Gaussians recovered by Neoverse already surpass current state-of-the-art reconstruction approaches~\cite{xu20254dgt, zhang2025monst3r}. We therefore treat the comparison with Neoverse as an upper-bound proxy for comparisons against the broader family of 4D reconstruction methods.

For ReCamMaster~\cite{bai2025recammaster}, which only supports novel-view video generation with a shared start frame and a fixed length of 81 frames, we adapt its inference as follows to obtain reasonable results for each target view $j$ following~\cite{wang2025fused}. We first construct a smooth trajectory from $T_{0,1}$ to $T_{j,1}$ over $81{-}F$ frames, followed by the target camera trajectory $\{T_{j,i}\}_{i=1}^{F}$. Accordingly, the first frame of the source video is repeated $81{-}F$ times to match the required video length. Finally, we extract the last $F$ frames as the result.

For SynCamMaster~\cite{bai2025syncammaster}, we reimplement a reference-video-conditioned variant following the method described in their paper, using the same base model as \methodname. The model architecture and training dataset follow its official implementation.

Another related work, Plenoptic Video Generation~\cite{fu2025plenoptic}, employs a 3D FOV-based video retrieval mechanism and generates each view autoregressively. Since its open-source code lacks several critical modules and the corresponding checkpoint, we are currently unable to compare against it directly.
\footnote{Related reproducibility issues have also been reported in \href{https://github.com/nvidia-cosmos/cosmos-transfer2.5/issues/191}{Issue~\#191} and \href{https://github.com/nvidia-cosmos/cosmos-transfer2.5/issues/212}{Issue~\#212} of the official repository.}
Nevertheless, the Single-View w/ iter. variant in our ablations can be regarded as a method analogous to Plenoptic Video Generation, where the context video size $k$ is set to $1$. As shown in Table~\ref{tab:ablation_xview}, jointly predicting multiple views better preserves cross-view consistency.

\subsection{Multi-View Configuration}
Evaluating cross-view structural alignment requires target views that offer both
substantial spatial baselines and sufficient field-of-view overlap. We satisfy
these requirements by configuring multiple target views through iterative rotation
and translation of the input camera poses. We derive target views by rotating around the
world's up-axis, where the sign of the rotation radius explicitly dictates an
inward-facing or outward-facing layout. Specifically, the inter-view rotation
angle is randomly sampled from $[15^{\circ}, 20^{\circ}]$ and the rotation
radius from $[-1, 3]$ meters. This orbit-style configuration ensures that
adjacent views share enough overlap for pixel-level alignment evaluation while
exposing hallucinated regions that are mutually visible across views, enabling
direct measurement of cross-view hallucination consistency.
Additionally, \methodname natively supports pure translational movements without rotation, as illustrated in
Figure~\ref{fig:result}.

\subsection{Evaluation on Our Constructed Dataset}
We evaluate our method and the baselines on 14 multi-view video clips from our dataset with ground-truth RGB images and depth maps.
These clips are excluded from model training. We compare the generated target-view videos directly with the ground-truth RGB videos.
As shown in Table~\ref{tab:mvgame_eval}, our method achieves the best performance across all three image quality metrics.

\begin{table*}[!htb]
    \centering
    \caption{\textbf{Evaluation on our constructed dataset.}}
    \resizebox{1.0\linewidth}{!}{
        \begin{tabular}{lcccccc}
            \toprule
            Method
            & Ours
            & Neoverse w/ iter.~\cite{yang2026neoverse}
            & Neoverse~\cite{yang2026neoverse}
            & SynCamMaster~\cite{bai2025syncammaster}
            & ReCamMaster~\cite{bai2025recammaster}
            & TrajectoryCrafter~\cite{yu2025trajectorycrafter} \\
            \midrule
            PSNR $\uparrow$
            & \textbf{20.36}
            & 17.63
            & 17.94
            & 15.91
            & 16.07
            & 17.03 \\
            SSIM $\uparrow$
            & \textbf{0.658}
            & 0.572
            & 0.594
            & 0.524
            & 0.557
            & 0.592 \\
            LPIPS $\downarrow$
            & \textbf{0.419}
            & 0.527
            & 0.509
            & 0.552
            & 0.586
            & 0.492 \\
            \bottomrule
        \end{tabular}
    }
    \label{tab:mvgame_eval}
\end{table*}

\section{Additional Ablations and Analysis}
\label{sec:additional_experiments}

\begin{figure}[t]
    \centering
    \includegraphics[width=1\linewidth]{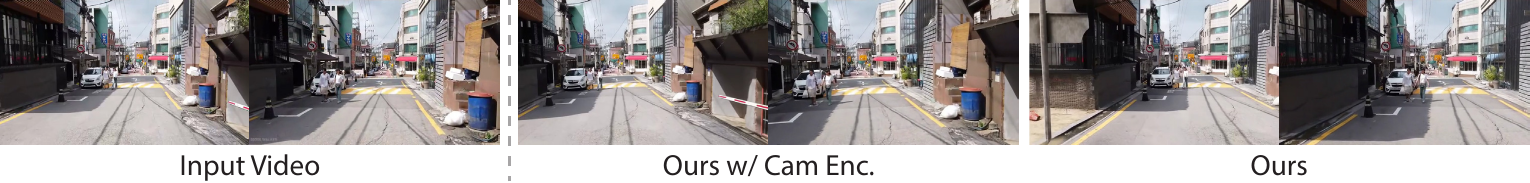}
    \vspace{-1.5em}
    \caption{\textbf{Ablation study on camera pose conditioning.} We shift the camera trajectory to the left to evaluate the ability for accurate spatial control. The camera encoder fails to follow the control signal and generates results similar to the input video. In contrast, our approach effectively anchors the extreme viewpoint shift, generating geometrically accurate results.}    \vspace{-1em}
    \label{fig:prope}
\end{figure}

\begin{figure*}[t]
    \centering
    \includegraphics[width=1\linewidth]{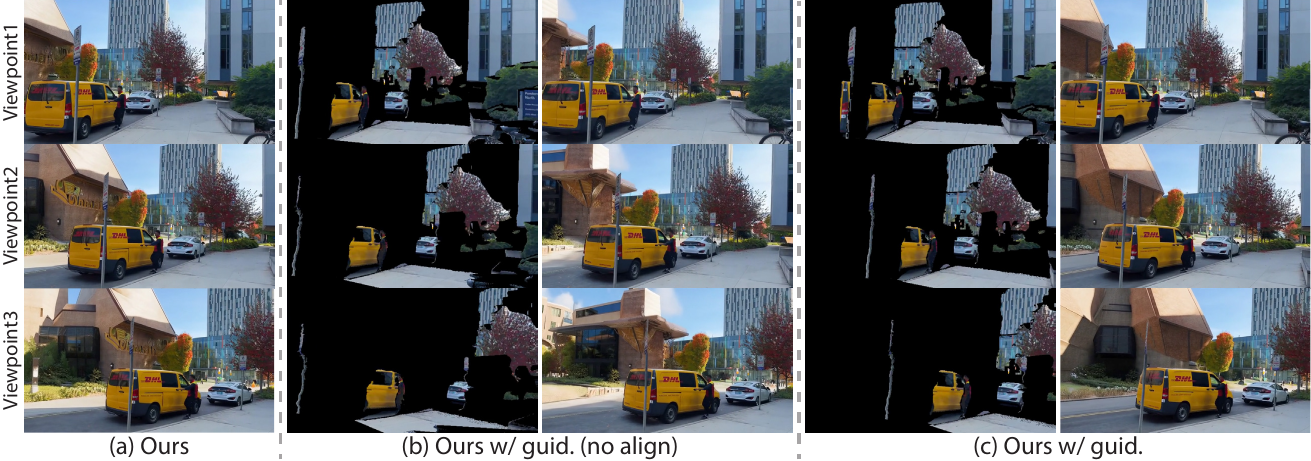}
    \vspace{-1.5em}
    \caption{\textbf{Analysis on explicit geometric guidance.} From left to right: (a) generation using only implicit conditioning (Ours); (b) unaligned guidance with its corresponding outputs (Ours w/ guid. (no align)); and (c) aligned guidance with final outputs (Ours w/ guid.). In (b) and (c), the left sub-columns show the warped frames, and the right show the generated views.}
    \vspace{-1em}
    \label{fig:guidance}
\end{figure*}

\begin{table}[t]
    \centering
    \caption{\small\textbf{Ablation study on the source of performance gain.} The best performance is in \textbf{boldface}, while the second best is \underline{underlined}.}
    \resizebox{1.0\linewidth}{!}{
        \begin{tabular}{@{}l ccccccc@{}}
            \toprule
            Method & FVD $\downarrow$ & KVD $\downarrow$ & RotErr-V $\downarrow$ & TransErr-V $\downarrow$ & PSNR-m $\uparrow$ & SSIM-m $\uparrow$ & MET3R $\downarrow$ \\
            \midrule
            Ours w/ SynCamVideo~\cite{bai2025syncammaster} & 381.81 & 0.51 & 0.35 & 0.53 & \underline{14.76} & \underline{0.355} & 0.118 \\
            Ours w/ MultiCamVideo~\cite{bai2025recammaster} & 317.39 & 0.48 & \underline{0.23} & \underline{0.33} & 14.10 & 0.334 & 0.130 \\
            \midrule
            Ours w/o arch & \underline{230.74} & \underline{0.24} & 0.53 & 0.60 & 13.76 & 0.352 & \underline{0.096} \\
            \midrule
            Ours & \textbf{215.27} & \textbf{0.21} & \textbf{0.11} & \textbf{0.08} & \textbf{17.67} & \textbf{0.440} & \textbf{0.092} \\
            \bottomrule
        \end{tabular}
    }

    \label{tab:performance_gain}
\end{table}

\begin{table*}[t]
    \centering
    \caption{\textbf{Robustness analysis under perturbations to estimated depth and camera intrinsics.}}
    \begin{tabular}{lccccccc}
        \toprule
        Method & FVD $\downarrow$ & KVD $\downarrow$ & RotErr-V $\downarrow$ &
        TransErr-V $\downarrow$ & PSNR-m $\uparrow$ & SSIM-m $\uparrow$ &
        MET3R $\downarrow$ \\
        \midrule
        Ours                 & 757.03 & 1.46 & 0.04 & 0.02 & 21.25 & 0.568 & 0.134 \\
        Ours\_depth\_05      & 761.50 & 1.48 & 0.04 & 0.03 & 21.22 & 0.571 & 0.133 \\
        Ours\_depth\_10      & 746.58 & 1.40 & 0.04 & 0.04 & 20.97 & 0.564 & 0.133 \\
        Ours\_depth\_20      & 767.87 & 1.52 & 0.04 & 0.03 & 21.32 & 0.574 & 0.129 \\
        Ours\_focal\_05      & 758.05 & 1.46 & 0.04 & 0.02 & 21.31 & 0.568 & 0.136 \\
        Ours\_focal\_10      & 748.06 & 1.38 & 0.04 & 0.04 & 20.76 & 0.559 & 0.138 \\
        Ours\_focal\_20      & 738.79 & 1.36 & 0.04 & 0.03 & 20.41 & 0.545 & 0.141 \\
        \bottomrule
    \end{tabular}
    \label{tab:geometry_robustness}
\end{table*}

\begin{table}[t]
    \centering
    \caption{\textbf{Ablation study on the number of generated views.} We evaluate the camera pose error under the same multi-view range while increasing the number of target views $n$.}
    \begin{tabular}{lccccccc}
        \toprule
        \multicolumn{1}{c}{$n$} & 2 & 3 & 4 & 5 & 6 & 7 & 8 \\
        \midrule
        RotErr-V / view $\downarrow$   & 0.027 & 0.026 & 0.025 & 0.026 & 0.026 & 0.026 & 0.026 \\
        TransErr-V / view $\downarrow$ & 0.030 & 0.020 & 0.016 & 0.016 & 0.019 & 0.019 & 0.018 \\
        \bottomrule
    \end{tabular}
    \label{tab:ablation_num_views}
\end{table}

\begin{table}[t]
    \centering
    \caption{\textbf{Cross-view consistency under increasing spatial coverage.} We fix the angular spacing between adjacent target views at 15 degrees while increasing the number of target views $n$.}

    \begin{tabular}{lccccccc}
        \toprule
        \multicolumn{1}{c}{$n$} & 2 & 3 & 4 & 5 & 6 & 7 & 8 \\
        \midrule
        PSNR-m $\uparrow$ & 20.90 & 21.44 & 21.34 & 21.40 & 21.37 & 21.28 & 21.13 \\
        SSIM-m $\uparrow$ & 0.536 & 0.560 & 0.562 & 0.574 & 0.571 & 0.570 & 0.563 \\
        \bottomrule
    \end{tabular}
    \label{tab:ablation_spatial_coverage}
\end{table}

\begin{table}[t]
    \centering
    \caption{\textbf{Ablation study on the choice of estimator.} The metrics below are calculated using Depth Anything 3~\cite{lin2026depth}.}
    \begin{tabular}{@{}l cccccc@{}}
    \toprule
    Method & RotErr-F $\downarrow$ & TransErr-F $\downarrow$ & RotErr-V $\downarrow$ & TransErr-V $\downarrow$ & PSNR-m $\uparrow$ & SSIM-m $\uparrow$  \\
    \midrule
    ReCamMaster~\cite{bai2025recammaster}        & 3.52 & 1805.38 & 0.62 & 3.60 & 12.41 & 0.397 \\
    TrajectoryCrafter~\cite{yu2025trajectorycrafter}  & 0.62 & 74.10 & 0.23 & 0.87 & 13.42 & 0.393\\
    SynCamMaster~\cite{bai2025syncammaster}       & 1.56 & 323.70 & 0.83 & 1.19 & 12.39 & 0.370 \\
    NeoVerse~\cite{yang2026neoverse}           & 0.68 & 367.49 & 0.26 & 1.73 & 12.94 & 0.383\\
    NeoVerse w/ iter.~\cite{yang2026neoverse}  & 0.82 & 149.35 & 0.32 & 2.16 & 12.42 & 0.366\\
    \midrule
    Ours               & \textbf{0.43} & 48.73 & 0.25 & 0.29 & 15.77 & 0.473\\
    Ours w/ guid.      & 0.45 & \textbf{43.69} & \textbf{0.20} & \textbf{0.26} & \textbf{16.12} & \textbf{0.483} \\
    \bottomrule
    \end{tabular}
    \label{tab:da3}
\end{table}

\begin{table}[t]
    \centering
    \caption{\textbf{Ablation study on computation cost.} We evaluate the runtime and memory consumption of \methodname under different numbers of target views $n$.}
    \begin{tabular}{@{}l ccccccc@{}}
    \toprule
    \multicolumn{1}{c}{$n$} & 2 & 3 & 4 & 5 & 6 & 7 & 8 \\
    \midrule
    Runtime (s) $\downarrow$  & 793   & 1070  & 1329  & 1602  & 1885  & 2216  & 2473  \\
    Memory (GB) $\downarrow$  & 45.87 & 50.27 & 54.67 & 59.07 & 63.47 & 67.86 & 72.26 \\
    \bottomrule
    \end{tabular}
    \label{tab:runtime_memory}
\end{table}

\PAR{Analysis on performance gain.}
We analyze the sources of the performance gain from two perspectives: the custom rendered multi-view data and the proposed architecture. To be specific, we implemented two variants:
\begin{itemize}[leftmargin=*]
    \setlength\itemsep{0em}
    \item Ours w/o data: We replace our constructed dataset with the multi-view video dataset with static cameras (Ours w/ SynCamVideo)~\cite{bai2025syncammaster} and moving cameras (Ours w/ MultiCamVideo)~\cite{bai2025recammaster}, isolating the effect of the additional training data.
    \item Ours w/o arch: We replace our camera-conditioning scheme with the learnable camera encoder used in prior works~\cite{bai2025syncammaster, bai2025recammaster}, isolating the effect of our multi-view attention with camera conditioning.
    This experiment can be viewed as a SynCamMaster~\cite{bai2025syncammaster} baseline fine-tuned on our constructed dataset.
\end{itemize}

As shown in Table~\ref{tab:performance_gain}, both the constructed dataset and the proposed architecture are essential to our method. The constructed dataset improves video realism and overall consistency, whereas the proposed architecture plays a critical role in cross-view geometric alignment and fine-grained appearance preservation.

\PAR{Analysis on camera pose conditioning.}
To further investigate the effectiveness of our design, we explore the results in out-of-distribution (OOD) test cases, as illustrated in Figure~\ref{fig:prope}. The conventional encoder tends to overfit the training camera configuration, failing to learn the complex mapping from raw camera poses to high-dimensional video tokens. In contrast, our conditioning scheme directly leverages relative camera poses to modulate the attention weights, ensuring accurate spatial transformations and robust generalization under unseen test scenarios.

\PAR{Analysis on robustness to noisy geometric guidance.}
We add more analysis about the explicit geometric guidance presented in Section~\ref{sec:method}. As shown in Figure~\ref{fig:guidance}(c), when the scale of the depth is aligned with the camera pose (Ours w/ guid.), our model anchors each target view with the warped frame and maintains consistency with the multi-view attention module. We show the results of directly applying the depth estimated by Pi3~\cite{wang2025pi} as guidance without scaling (Ours w/ guid. (no align)). In this situation our model learns to ignore the incorrect conditioning signal and fall back to the case with implicit camera pose conditioning (Ours) as shown in Figure~\ref{fig:guidance}(b).
We attribute this to the inherent noise in the depth estimation and alignment process during training data construction. By observing these imperfect condition-target pairs during training, the network naturally learns when to discard them during inference.

To further provide quantitative robustness analysis to errors in estimated depth and camera intrinsics, we separately perturb the depth maps and focal lengths by 5\%, 10\%, and 20\% (Ours\_depth\_$x$ and Ours\_focal\_$x$, where $x = 05$, $10$, or $20$). We randomly select 10 video clips and run View4D with the perturbed geometric conditions, comparing all settings against the unperturbed baseline on the same clips. As shown below, our method maintains comparable generation quality and cross-view consistency across the tested perturbation levels, supporting its robustness to errors in depth and camera intrinsics from geometry estimation~\cite{wang2025pi}.

\PAR{Analysis on the number of target views.}
To study the performance of \methodname under different numbers of target views, we conduct an ablation study by varying the number of target views $n$ within the same multi-view range.
As shown in Table~\ref{tab:ablation_num_views}, the per-view rotation and translation errors remain stable as the number of target views increases.
These results demonstrate that our framework can handle varying numbers of target views while maintaining geometric accuracy thanks to the multi-view attention module with the projection matrix as relative positional encoding.

To further analyze how the cross-view appearance consistency changes as the number of views and spatial coverage increase, we fix the angular spacing between adjacent views at 15 degrees while increasing the number of target views.
We evaluate PSNR-m and SSIM-m between adjacent views. As shown in Table~\ref{tab:ablation_spatial_coverage}, our method maintains cross-view consistency as both the number of views and spatial coverage increase.

\PAR{Analysis on the choice of estimator.}
We adopt Pi3~\cite{wang2025pi} as our default estimator for both camera poses and depth, as we find it most robust on dynamic monocular videos and sparse multi-view images. To verify that our conclusions are not estimator-dependent, we re-evaluate both the camera pose errors and the pixel-level fidelity metrics (PSNR-m and SSIM-m) using Depth Anything 3~\cite{lin2026depth}. As shown in Table~\ref{tab:da3}, our method consistently outperforms all baselines regardless of the estimator choice.

\PAR{Analysis on computation cost.}
We measure the runtime and memory cost of \methodname on a single GPU, and report how they scale as the number of generated views increases. The number of generated frames and the resolution are set to 49 and 480 × 832, respectively. As shown in Table~\ref{tab:runtime_memory}, both runtime and memory scale approximately linearly with the number of views. Notice that both the runtime and memory cost can be further reduced by running on multiple GPUs.

\section{Additional Visualizations}

\begin{figure*}[!htb]
    \centering
    \includegraphics[width=1\linewidth]{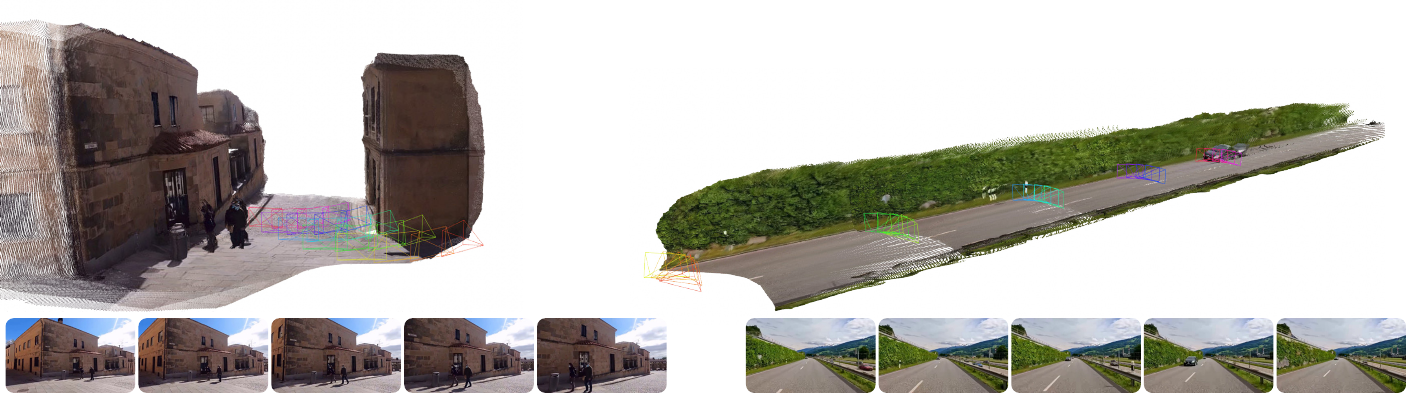}
    \caption{\textbf{Visualization of 3D point clouds.} Given the multi-view videos generated by \methodname, we sample a few frames (e.g., 5) and estimate their per-frame depth as in Section~
    \ref{subsec:pix_err}. The multi-view frames are then unprojected into point clouds, which are fused into a unified 3D point cloud using estimated camera poses. The bottom row shows the corresponding sample frames.}
    \label{fig:point_cloud}
\end{figure*}

\PAR{Point cloud visualization.}
To inspect cross-view consistency, we extract multi-view images across multiple frames, estimate their depth using Pi3, and unproject them into 3D space.
As shown in Figure~\ref{fig:point_cloud}, the fused point clouds preserve plausible 3D structures without severe structural collapse.
Notably, planar regions such as the ground align reasonably well across different frames and viewpoints, qualitatively demonstrating the spatio-temporal coherence of \methodname.

\begin{figure*}[p]
    \centering
    \includegraphics[width=\linewidth,height=0.91\textheight,keepaspectratio]{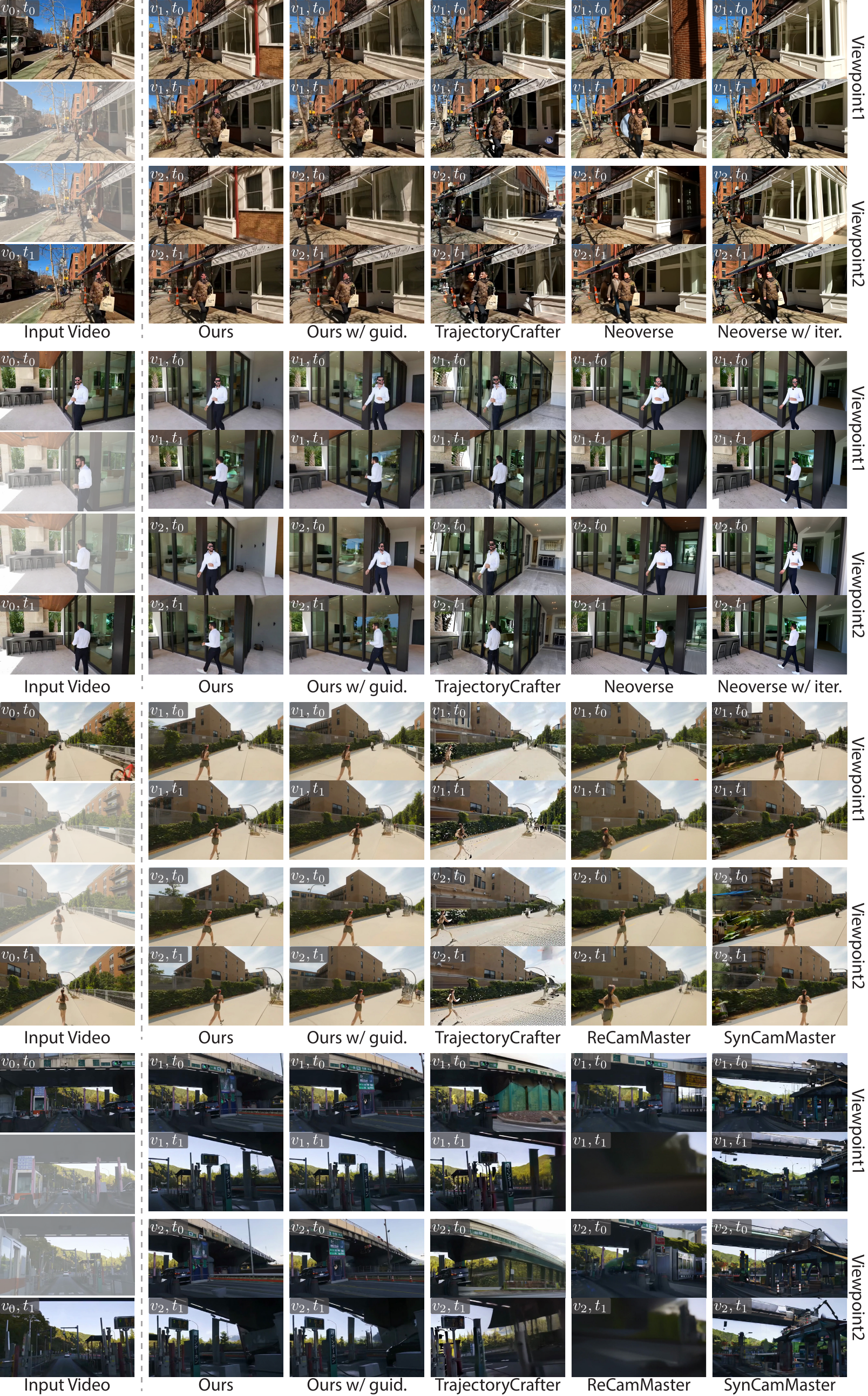}
  \caption{\textbf{Additional qualitative comparisons with state-of-the-art methods.} The visualization follows the same layout and notation as Fig.~\ref{fig:comparison}.}
  \label{fig:comparison_supp}
\end{figure*}

\PAR{Additional visual comparisons.}
We present additional qualitative comparisons with baseline methods in Figure~\ref{fig:comparison_supp}. The results demonstrate that
\methodname consistently produces high-fidelity novel views while maintaining strong cross-view consistency across diverse scenarios.

\begin{figure*}[p]
    \centering
    \includegraphics[width=\linewidth,height=0.91\textheight,keepaspectratio]{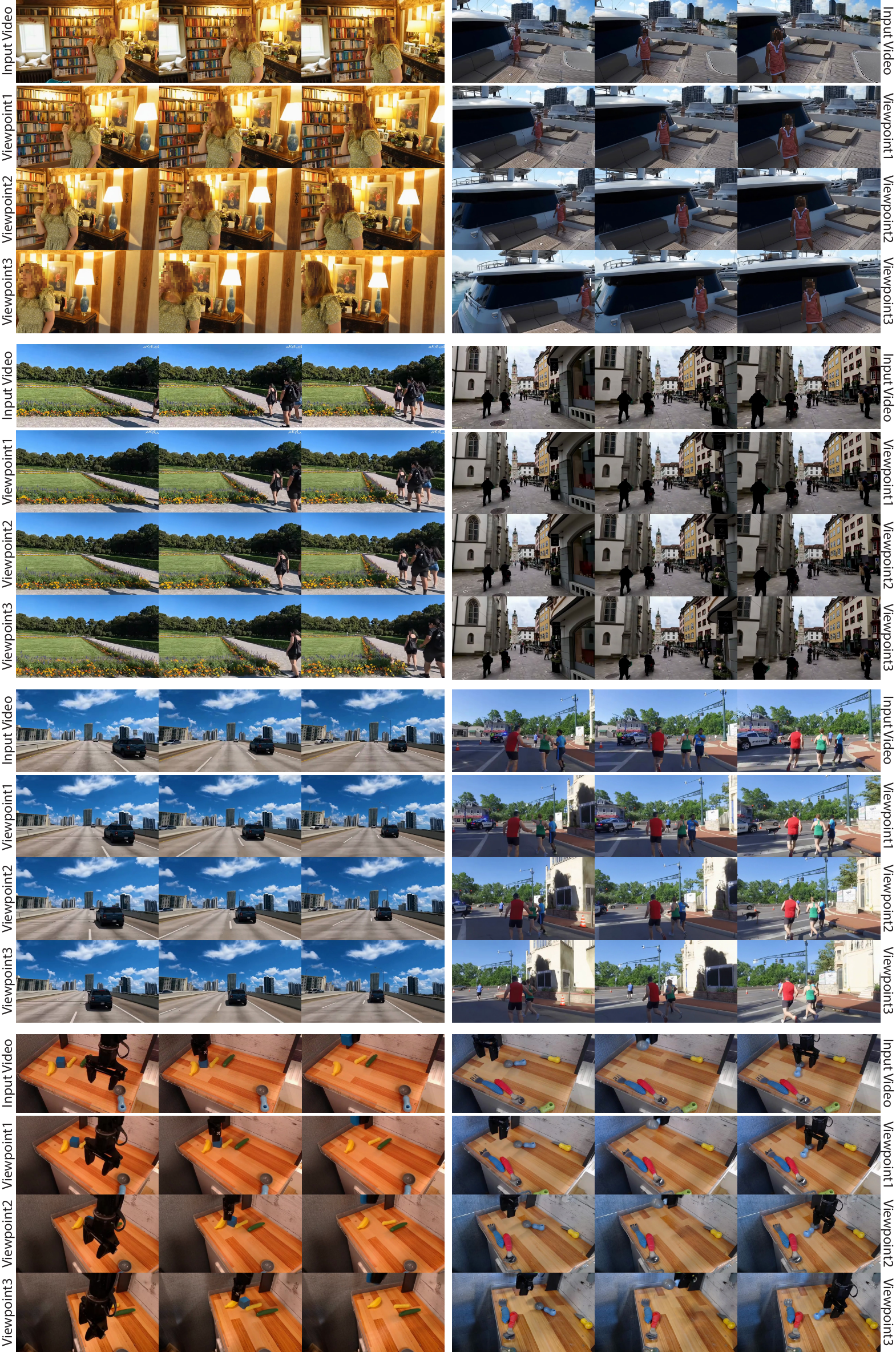}
    \caption{\textbf{Additional generation results of \methodname}}
    \label{fig:result_supp}
\end{figure*}

\PAR{Additional visual results}
We present additional visual results in Figure~\ref{fig:result_supp}. Given challenging in-the-wild input videos, \methodname generates consistent, high-fidelity multi-view videos, demonstrating its
potential for a wide range of applications such as world model, autonomous driving, robotics and virtual reality.
It is also worth noting that \methodname produces reasonable results for static-camera input videos, which can be regarded as a special case where the camera remains fixed over time.

\clearpage
\section{User Study Interface}
\begin{figure*}[!htbp]
    \centering
    \includegraphics[width=0.77\linewidth]{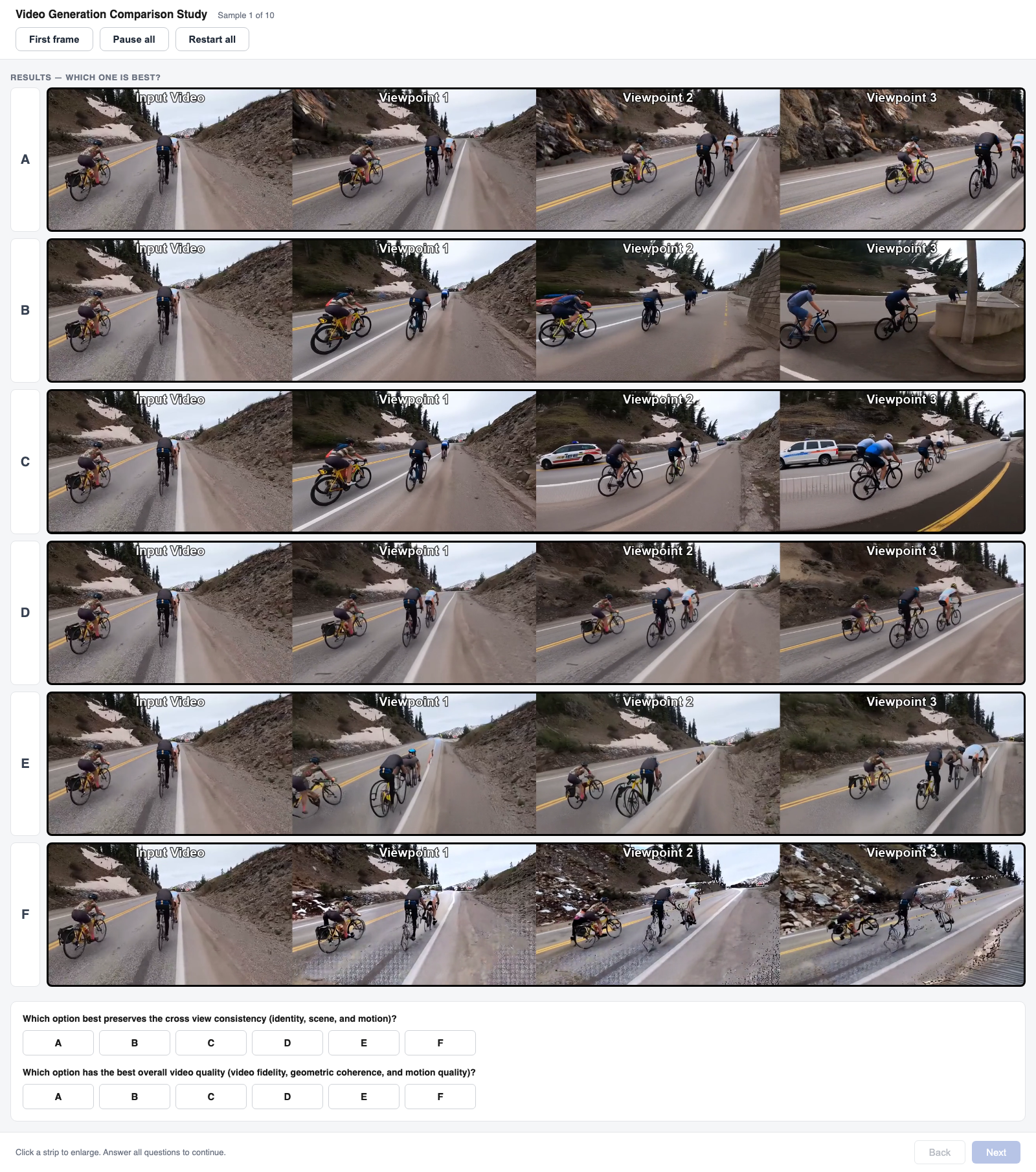}
    \caption{\textbf{Human user study interface.}}
    \label{fig:user_study_interface}
\end{figure*}

Figure~\ref{fig:user_study_interface} illustrates the interface used for the human study described in Section~\ref{sec:comparison_results}.
For each test case, we present the results of \methodname and all baseline methods in a randomized order and ask participants to independently select the best result in terms of video quality and cross-view consistency.
The interface provides three playback controls---\textit{First frame}, \textit{Pause all}, and \textit{Restart all}---to facilitate careful comparison. Before the study, participants are also provided with instructions and representative positive and negative examples to familiarize them with the evaluation criteria.

\section{Limitations}
\label{sec:limitations}

Constrained by available computational resources and training data, our model is trained at a moderate scale, limiting its generative upper bound. However, our proposed explicit geometric guidance and relative projective positional encoding are fundamentally model-agnostic. We expect that simply scaling up the training corpus and deploying more powerful foundation models will naturally unlock higher generation quality and stronger open-world generalization, establishing a highly scalable baseline for future research.

\end{document}